\documentclass[10pt,twocolumn,letterpaper]{article}

\usepackage[pagenumbers]{cvpr}

\usepackage{booktabs}
\usepackage{microtype}
\usepackage{tabularx,multirow,array,amsmath,amssymb}
\usepackage{needspace,placeins,float,dblfloatfix}
\newcommand{\mydisplayskips}{%
  \setlength\abovedisplayskip{4pt plus 2pt minus 2pt}%
  \setlength\belowdisplayskip{4pt plus 2pt minus 2pt}%
  \setlength\abovedisplayshortskip{2pt plus 1pt}%
  \setlength\belowdisplayshortskip{2pt plus 1pt}}
\makeatletter
\g@addto@macro\normalsize{\mydisplayskips}
\makeatother
\AtBeginDocument{\mydisplayskips}

\usepackage{enumitem}
\setlist{nosep, leftmargin=*}

\newcommand{\mypara}[1]{\vspace{0.2em}\noindent\textbf{#1}}

\usepackage{balance}

\definecolor{cvprblue}{rgb}{0.21,0.49,0.74}
\usepackage[pagebackref,breaklinks,colorlinks,allcolors=cvprblue]{hyperref}

\title{DemoPrior: Learning a One-Shot Demo-to-Action Policy for Unseen Robot Tasks}

\author{
Minghao Liu \quad Xueyi Zhang \quad Hrishika Bista \quad Kai Wang \\
Tianyi Wang \quad Jielong Cheng \quad Lei Li$^{*}$ \quad Xun Zhao$^{*}$ \\[0.4em]
University of Virginia \\[0.3em]
{\small Project page: \href{https://demoprior2026.github.io/}{\texttt{demoprior2026.github.io}}}
}

\begin{document}
\twocolumn[{%
\renewcommand\twocolumn[1][]{#1}%
\maketitle
\begin{center}
    \centering
    \captionsetup{type=figure}
    \includegraphics[width=\textwidth]{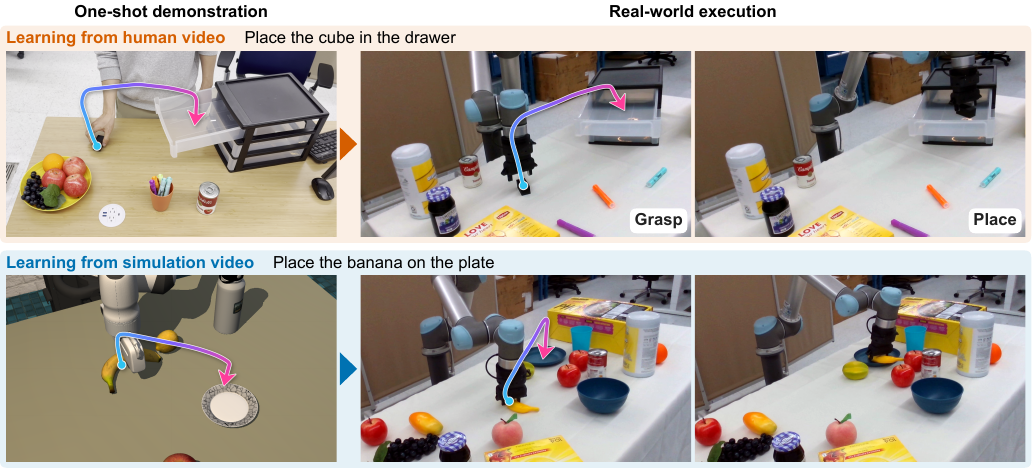}
    \vspace{-20pt}
    \captionof{figure}{
    \textbf{DemoPrior executes unseen manipulation tasks based on a single
demonstration video.}
Examples show human and simulated robot demonstrations (left)
and their corresponding real-world robot executions (right).
DemoPrior transfers the demonstrated motion into the robot's action space
as an action draft, and trains a VLA to refine this draft into
executable actions, \emph{without} task-specific policy updates.
}
    \label{fig:teaser}
\end{center}%
}]

\iftoggle{cvprfinal}{%
  \begingroup
  \renewcommand{\thefootnote}{\fnsymbol{footnote}}%
  \footnotetext[1]{Corresponding authors.}%
  \endgroup
}{}

\begin{abstract}
We propose {DemoPrior}, a one-shot video-to-action approach that learns a vision-language-action (VLA) policy to imitate unseen
manipulation tasks from a single demonstration video.
Existing approaches either learn adaptation mechanisms whose generalization remains
tied to the tasks and variations covered during training, or use a test-time
demonstration mainly as a weak conditioning signal or trajectory initialization.
We instead learn a transferable demo-to-action policy that generalizes
to unseen tasks from a single demonstration.
Our key insight is that a demonstration provides two complementary forms of
task information: semantic structure specifying \emph{what} entities and
interactions matter, and task-relative spatial structure specifying \emph{how}
the behavior should unfold in space.
DemoPrior extracts these semantic and spatial cues from the video, transfers
them to the current scene, and maps them into an action-space prior.
A flow-based VLA is trained to refine this prior using closed-loop
observations, learning to imitate the demonstrated behavior
rather than generating actions from scratch for an unseen task.
At test time, a single demonstration can therefore guide an unseen
manipulation task without any task-specific policy update.
Across our unseen-task evaluations, DemoPrior substantially improves
demonstration-based task execution.
In real-world experiments, DemoPrior achieves at least
40\% average success on unseen tasks using demonstration
videos from real robots, humans, AI generation, and simulation.
\end{abstract}

\section{Introduction}
\label{sec:intro}

Humans can often learn a new manipulation task from a single demonstration by
understanding not only the desired outcome, but also which entities matter,
how they interact, and how the behavior should unfold in space
\citep{argall2009survey,duan2017oneshot,finn2017oneshotvisual,
yu2018daml,dasari2021transformers}.
For robots, the corresponding challenge is not simply to imitate the observed
motion, but to distill task-relevant information from the demonstration into
executable behavior across different scenes, object configurations, or
embodiments.
When a demonstrated task is absent from the policy's training data distribution, this
requires inferring new behavior while retaining the pretrained policy's
perception and closed-loop control capabilities.
We thus ask:
\emph{can a robot learn a transferable demo-to-action policy
to execute unseen tasks from a single demonstration,
without task-specific policy updates?}

Large-scale vision-language-action (VLA) models have substantially improved
general-purpose robot control through robot data and vision-language
pretraining
\citep{rt2,openvla,pi0,pi05}.
A growing line of work further studies one-shot robot learning, where a robot
must acquire a new behavior from only one or a few demonstrations.
These approaches span in-context or task adaptation for pretrained policies,
single-video imitation, and cross-embodiment transfer
\citep{ricl,mosvla,vivla,demodiffusion,uniskill,okami}.
However, demonstrations are still commonly treated as task-specific conditions,
representations, or trajectories, instead of serving as sources of reusable task
structure that can be systematically learned and transformed into executable behavior.
How to learn such a general demonstration-to-action policy therefore remains
underexplored.

We propose {DemoPrior}, a one-shot video-to-action approach that learns
a demo-to-action policy transferable to unseen tasks.
From a demonstration video, DemoPrior first extracts
\emph{semantic structure}, describing task-relevant entities and interactions,
and \emph{task-relative spatial structure}, describing the associated motion
trajectory.
These structures are then grounded in the execution scene and mapped into an
action-space prior, which we call the action draft.
A flow-based VLA is trained to imitate the demonstrated behavior using this
structure and closed-loop observations, allowing a new task to be specified by the demonstration alone, without any task-specific parameter update.

Specifically, semantic structure identifies and matches task-relevant objects across the demonstration and execution scenes. Spatial structure describes how the end-effector moves relative to these objects, including where to grasp an object and how to move it to open or close an articulated object.
The resulting action draft directly initializes flow-based action
generation, allowing the VLA backbone to refine it using current
observations~\citep{pi0,flowmatching}.
A draft trust level controls how much of the draft is preserved, while leaving
execution-sensitive components adaptable through closed-loop control.
In short, the VLA learns to imitate demonstrated behavior without generating
actions from scratch for unseen tasks.

We evaluate the generalization of DemoPrior across tasks, scenes, and
demonstration sources on LIBERO~\citep{libero},
SimplerEnv~\citep{simplerenv}, and a real-world UR5 robot.
Our results show that DemoPrior executes unseen manipulation tasks
using demonstration videos from different sources and scenes,
without task-specific policy finetuning.
By focusing on semantic and task-relative spatial structure,
DemoPrior does not require demonstrations to share the same
embodiment or visual scene as the execution robot (Fig.~\ref{fig:teaser}).
In real-world experiments, DemoPrior achieves an average success rate
of at least 40\% on unseen tasks with each demonstration source,
including real robot, human, AI-generated, and simulation videos.

In summary, our main contributions are:
\begin{itemize}[leftmargin=*, labelwidth=1.5em, labelsep=0.5em,
topsep=-0.5em, itemsep=0em, parsep=0em]
    \item We learn a transferable demo-to-action policy that enables
    robots to execute unseen tasks from a single demonstration,
    without task-specific policy updates.

    \item DemoPrior maps demonstration-derived structure into an
    action draft and trains a flow-based VLA to refine it
    into executable actions through closed-loop control, with a
    draft trust level that preserves reliable task structure.

    \item DemoPrior demonstrates generalization across tasks, scenes, and demonstration sources on LIBERO, SimplerEnv, and a real-world robot. In real-world experiments, DemoPrior achieves at least 40\% average success on unseen tasks for each demonstration source, using the trained policy without further fine-tuning for these new tasks.
\end{itemize}
\section{Related works}
\label{sec:formatting}

\mypara{Vision-language-action models.}
Vision-language-action (VLA) models combine visual perception, language
understanding, and low-level control through large-scale robot data and
vision-language pretraining~\citep{roboflamingo,smolvla,flower}.
Generalist policies such as RT-1~\citep{rt1}, Octo~\citep{octo},
RT-2~\citep{rt2}, OpenVLA~\citep{openvla}, and
$\pi_0$~\citep{pi0} broaden task, scene, and embodiment coverage.
Recent work further improves new-task adaptation through in-context learning,
composable behavior representations, demonstration conditioning, and additional
generalization training~\citep{ricl,mosvla,vivla,univla,pi05}.

These approaches improve VLA generalization, but their transfer capabilities
are typically learned from the task and variation coverage available during
training.
A less explored direction is to fine-tune a pretrained VLA into a reusable
policy that converts task-relevant structure from a test-time demonstration
into executable actions.
DemoPrior targets this capability through a reusable
\emph{demonstration-to-action transformation}.

\mypara{Learning robot manipulation from videos.}
Videos provide information beyond task goals by capturing object interactions,
motion, and spatial structure~\citep{tcn,atm,track2act}.
They have therefore been used to learn transferable representations, states,
rewards, and action-related knowledge from action-free data
~\citep{im2flow2act,avdc,r3m,shao2021concept2robot,liv,roboclip,vip}.
More recent methods learn latent actions and transferable
representations from heterogeneous or cross-embodiment videos
~\citep{lapa,univla,xskill,uniskill}.

These representations provide useful abstractions for transfer, but compact
video representations can discard task-specific spatial and interaction
structure needed to execute a new task.
DemoPrior instead preserves semantic and task-relative spatial structure from
the demonstration and transfers them into the action space for action generation.

\mypara{One-shot imitation from demonstrations.}
One-shot imitation studies how a robot can learn a manipulation task from a
single demonstration
~\citep{duan2017oneshot,finn2017oneshotvisual,yu2018daml,
dasari2021transformers}.
Geometry- and correspondence-based approaches transfer demonstrated behavior
using object correspondences, 3D structure, trajectories, or functional
relations~\citep{orion,robotseerobotdo,okami,functo,mimicfunc}.
Recent methods further combine one-shot demonstrations with learned policies
through trajectory initialization, demonstration conditioning, latent
planning, or test-time adaptation
~\citep{demodiffusion,vivla,seetraceact,wamttt}.

Across these approaches, the demonstration is commonly used as a
representation, conditioning signal, initialization, or input to a transfer
procedure.
What remains less explored is a reusable policy-level mapping from
demonstration-derived task structure to executable behavior.
DemoPrior addresses this gap by extracting semantic and task-relative spatial
structure from a single demonstration, converting it into an action draft, and
fine-tuning a flow-based VLA to learn a reusable
\emph{demonstration-to-action transformation}.
At test time, a new task is introduced through the demonstration alone,
without task-specific parameter updates.

\begin{figure*}[t]
    \centering
    \includegraphics[width=\textwidth]
    {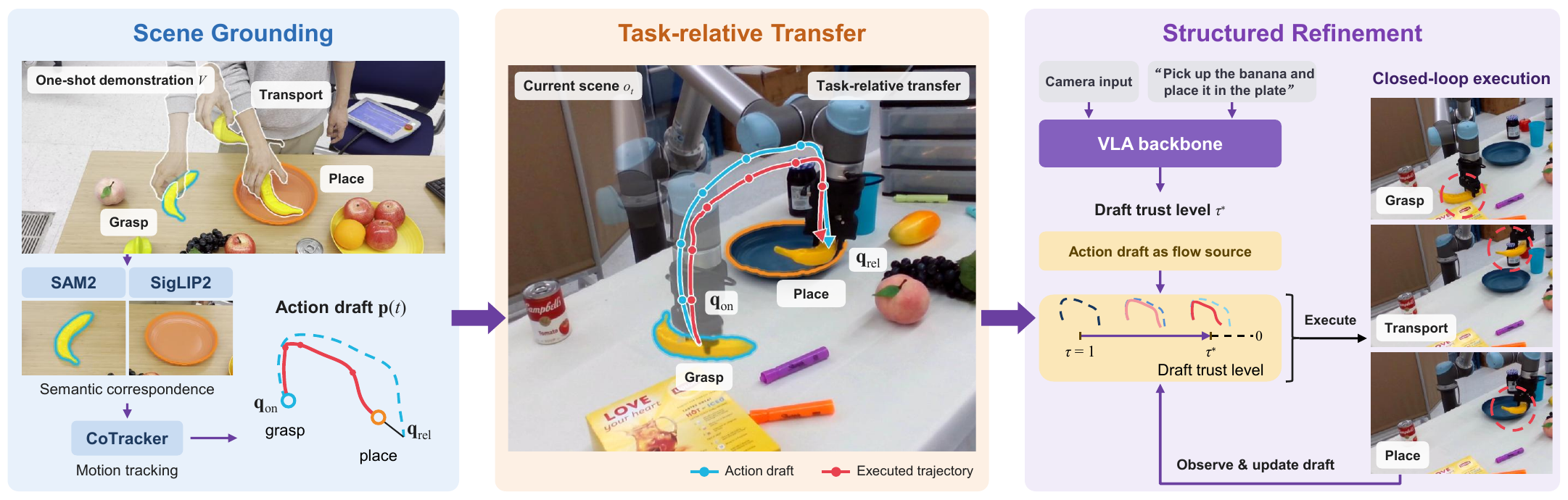}
    \vspace{-20pt}
    \caption{
    \textbf{Overview of DemoPrior.}
Given a single demonstration video, DemoPrior extracts
task-relevant semantic information and motion trajectories
through scene grounding (left).
The extracted structure is transferred to the current scene
to construct an action draft (middle).
A VLA backbone learns a generalizable
\emph{demonstration-to-action} policy by refining
the action draft into executable actions.
The draft trust level $\tau^*$ balances the preservation
of demonstration-derived structure and execution-specific
corrections, while closed-loop feedback continuously
updates the action draft (right).
    }
    \label{fig:overview}
    \vspace{-5mm}
\end{figure*}
\section{Method}
\label{sec:method}

We propose \textit{DemoPrior}, a one-shot video-to-action framework that converts a demonstration video into an action draft and refines it into executable robot actions.
The key idea is to separate the task structure provided
by the demonstration, including object interactions and
motion, from the execution-specific adjustments handled
by the VLA in the current scene.
As shown in Fig.~\ref{fig:overview}, DemoPrior extracts
semantic and spatial cues from the video, transfers
them to the current scene, and maps them into an
\emph{action draft} (Sec.~\ref{sec:skill_transfer}).
A pretrained flow-based VLA is then fine-tuned to
refine the draft into executable robot actions using
observations (Sec.~\ref{sec:skill_generation}).

\mypara{Problem formulation.}
Given a demonstration video $V$, a language instruction $\ell$, and a scene observation
$o_t$ at time $t$, the goal is
to execute the demonstrated task in the current scene,
including tasks unseen during policy training.
The demonstration $V$ provides \emph{semantic structure},
which identifies task-relevant objects and their
interactions, and \emph{spatial structure}, which
describes the corresponding end-effector motion.
Since the demonstration and execution scenes may differ
in viewpoint, object locations, and embodiment, the
demonstrated motion must be adapted to the execution scene.
The transferred motion is expressed in the target
robot's action space $\mathcal A\subseteq\mathbb R^{d_a}$,
where $d_a$ is the action dimensionality.
The flow-based VLA predicts action chunks of length $H$, denoted
by $\mathbf A_t\in\mathbb R^{H\times d_a}$.

\subsection{From Demonstration to Action Draft}
\label{sec:skill_transfer}

This stage transfers the demonstrated motion to the
current scene by matching task objects and interaction
locations, then converts it into an action-space draft.

\mypara{Semantic and spatial grounding.}
Task-relevant objects, including manipulated objects and
targets, are identified from the language instruction.
As shown in Fig.~\ref{fig:overview} (left),
SAM2~\citep{sam2} segments these objects in the video $V$
and the current scene observation $o_t$.
SigLIP2~\citep{siglip2} then establishes semantic matches
between the segmented objects across scenes, allowing
the same task objects to be located even when their
appearances and positions differ.

To reconstruct the 3D demonstration scene from the monocular video $V$,
we use MoGe-2~\citep{moge2} to estimate the camera field of
view and a per-pixel 3D point map from its first frame.
RANSAC is used to fit the support plane, whose unit
normal defines the vertical axis $\hat{\mathbf z}$.
The reconstructed geometry is then used to locate
the grasp and release points in 3D and reconstruct
the demonstrated motion from 2D tracking.
In the execution scene, 3D object locations are
obtained directly from depth camera observations and object
masks.

CoTracker~\citep{cotracker} tracks the demonstrator's
end-effector (robot gripper or human hand) and relevant
objects throughout the video, yielding a continuous
2D trajectory $\mathbf e(t)\in\mathbb R^2$.
The joint 2D motion of the tracked end-effector and
manipulated object identifies the grasp frame
$t_{\mathrm{on}}$, when the end-effector contacts and
begins moving the object, and the release frame
$t_{\mathrm{rel}}$, when it detaches from the object
upon placement.
These events define two spatial anchors: the grasp
point $\mathbf q_{\mathrm{on}}\in\mathbb R^3$, taken as
the centroid of the manipulated object's reconstructed
3D point cloud, and the release point
$\mathbf q_{\mathrm{rel}}\in\mathbb R^3$, obtained by
intersecting the support plane with the camera ray
through the midpoint of the object's bottom mask edge
at $t_{\mathrm{rel}}$.

\mypara{Task-relative spatial transfer.}
The demonstration specifies how the end-effector moves
between interactions, but their locations may change
in the execution scene.
The motion is therefore transferred relative to the matched grasp and release points, preserving the demonstrated motion pattern across new interaction locations, as shown in Fig.~\ref{fig:overview} (middle).

First, we reconstruct the 3D trajectory in the
demonstration scene using the first-frame geometry
and the 2D motion tracked throughout the video.
The tracked 2D trajectory is adjusted to align its
endpoints with the projected grasp and release points:
\begin{equation}
\begin{split}
\tilde{\mathbf e}(t) = \mathbf e(t)
&+ (1-\alpha(t))\big(\operatorname{proj}(\mathbf q_{\mathrm{on}})-\mathbf e(t_{\mathrm{on}})\big) \\
&+ \alpha(t)\big(\operatorname{proj}(\mathbf q_{\mathrm{rel}})-\mathbf e(t_{\mathrm{rel}})\big),
\end{split}
\label{eq:anchor_2d}
\end{equation}
where $\alpha(t)=(t-t_{\mathrm{on}})/(t_{\mathrm{rel}}-t_{\mathrm{on}})$
for $t\in[t_{\mathrm{on}},t_{\mathrm{rel}}]$, and
$\operatorname{proj}(\cdot)$ is camera projection
using the estimated intrinsics.
The interpolation aligns the endpoints while
retaining the intermediate motion from 2D tracking.

To reconstruct the 3D motion, we use a planar
approximation defined by the grasp and release
points $\mathbf q_{\mathrm{on}}$ and
$\mathbf q_{\mathrm{rel}}$ and the vertical axis
$\hat{\mathbf z}$.
Each adjusted 2D point is back-projected along
its camera ray onto this vertical plane $\Pi$,
yielding the demonstration trajectory
$\mathbf x(t)\in\Pi$.
The trajectory is represented by normalized
grasp-to-release progress $\lambda(t)$ and
vertical elevation $h(t)$ along $\hat{\mathbf z}$:
\begin{equation}
\mathbf x(t)
=
\mathbf q_{\mathrm{on}}
+
\lambda(t)(\mathbf q_{\mathrm{rel}}-\mathbf q_{\mathrm{on}})
+
h(t)\hat{\mathbf z}.
\label{eq:plane_decomposition}
\end{equation}

Next, we transfer the reconstructed trajectory
to the execution scene by adapting its grasp and
release points to the current object locations.
The target grasp point $\mathbf q'_{\mathrm{on}}$ is
the manipulated object's current 3D position.
When a separate target object is present, the release
point preserves its demonstrated spatial relation:
\begin{equation}
\mathbf q'_{\mathrm{rel}}
=
\mathbf d' + (\mathbf q_{\mathrm{rel}} - \mathbf d),
\label{eq:target_release}
\end{equation}
where $\mathbf d$ and $\mathbf d'$ are the target
object's reference positions in the demonstration
and execution scenes, respectively.
For tasks with no separate target, such as drawer
pulling, the demonstrated displacement is retained
by setting
$\mathbf q'_{\mathrm{rel}}=\mathbf q'_{\mathrm{on}}+
(\mathbf q_{\mathrm{rel}}-\mathbf q_{\mathrm{on}})$.
The transferred trajectory uses the new interaction
points and the demonstrated motion profile
$\lambda(t)$ and $h(t)$:
\begin{equation}
\mathbf p(t)
=
\mathbf q'_{\mathrm{on}}
+
\lambda(t)(\mathbf q'_{\mathrm{rel}}-\mathbf q'_{\mathrm{on}})
+
\kappa h(t)\hat{\mathbf z},
\label{eq:spatial_transfer}
\end{equation}
where $\kappa\ge 1$ scales the vertical motion to
maintain sufficient clearance above target rims.
For multi-stage tasks with several interactions,
the demonstration is partitioned into consecutive
$(t_{\mathrm{on}},t_{\mathrm{rel}})$ segments.
Each segment is transferred separately before the
resulting trajectories are concatenated.

A pre-grasp motion is added to connect the robot's
current end-effector position to $\mathbf q'_{\mathrm{on}}$.
Its positional offset decays to zero at the grasp
point, preserving the planned interaction locations.
The full trajectory is then uniformly resampled in
time so that the grasp and release events occur at
the same relative temporal positions as in the video.

\mypara{Action draft construction.}
The transferred trajectory $\mathbf p$ and interaction
events $\mathcal I$ are mapped to the robot's action
space through an embodiment mapping operator
$\mathcal C_{\mathcal A}$, where $\mathcal I$ specifies
gripper actions at $t_{\mathrm{on}}$ and $t_{\mathrm{rel}}$.
The action draft specifies the transferred trajectory
and grasp/release actions. The VLA generates the
remaining action dimensions that require depth or
embodiment-specific information
(Sec.~\ref{sec:skill_generation}).
Let $\mathcal F\subseteq\{1,\ldots,d_a\}$ denote
the action dimensions not specified by the draft.
Like the predicted action chunk $\mathbf A_t$, the
action draft contains $H$ consecutive action steps,
each with $d_a$ dimensions.
For step $h$ and specified action dimension
$j\notin\mathcal F$, the draft action value
$p_{h,j}$ is

\begin{equation}
p_{h,j}
=
\left[
\mathcal C_{\mathcal A}(\mathbf p,\mathcal I)
\right]_{h,j},
\qquad j\notin\mathcal F,
\label{eq:action_draft}
\end{equation}
These values are normalized using the target
robot's action statistics; unspecified dimensions
are initialized to zero for flow generation.

\subsection{From Action Draft to Executable Actions}
\label{sec:skill_generation}

The action draft provides the demonstrated motion structure, while a pretrained flow-based VLA is fine-tuned to refine it into executable robot actions based on the current scene and robot state, as shown in Fig.~\ref{fig:overview} (right).

\mypara{Action draft as flow source.}
Standard flow-based VLAs~\citep{pi0,flowmatching}
generate actions from Gaussian noise at $\tau=1$,
following a learned velocity field toward the action
at $\tau=0$, where $\tau\in[0,1]$ denotes the flow
progression.
DemoPrior starts the flow from the transferred action draft.
For the normalized draft action value $\bar p_{h,j}$,
the flow source $\mathbf S\in\mathbb R^{H\times d_a}$ is
\begin{equation}
s_{h,j}
=
\begin{cases}
\bar p_{h,j}+\sigma\epsilon_{h,j},
& j\notin\mathcal F,\\[3pt]
0,
& j\in\mathcal F,
\end{cases}
\qquad
\boldsymbol{\epsilon}\sim\mathcal N(\mathbf 0,\mathbf I),
\label{eq:skill_source}
\end{equation}
where $\sigma$ controls the Gaussian noise added
during training to improve robustness.
At inference, $\sigma=0$.
The flow refines the transferred motion and predicts
the action dimensions left unspecified by the demonstration.

\mypara{Learning draft-to-action refinement.}
The VLA learns a generalizable
demo-to-action policy that transforms
action drafts into executable robot actions.
Following the conditional flow-matching
objective~\citep{pi0,flowmatching}, the draft-conditioned
source $\mathbf S$ and normalized expert action
chunk $\bar{\mathbf A}$ define the interpolation
path $\mathbf X_\tau=\tau\mathbf S+
(1-\tau)\bar{\mathbf A}$, with
$\tau\sim\mathcal U(0,1)$.
The VLA predicts the velocity field from
$\mathbf X_\tau$ at $\tau$, conditioned on the
current scene observation $o_t$ and language
instruction $\ell$, and is trained using
\begin{equation}
\mathcal L_{\mathrm{CFM}}(\theta)
=
\mathbb E\left[
\left\|
v_\theta(\mathbf X_\tau,\tau,o_t,\ell)
-
(\mathbf S-\bar{\mathbf A})
\right\|_2^2
\right].
\label{eq:flow_loss}
\end{equation}
Through multi-task training, the VLA learns to
refine action drafts into executable robot actions
using current observations.
At test time, DemoPrior executes unseen manipulation
tasks from a single demonstration video without
task-specific policy updates.

\mypara{Structure-constrained action generation.}
During generation, the action draft provides the
demonstrated motion structure, while the VLA refines
the robot actions using current observations.
Full flow integration may overwrite the motion
provided by the action draft.
A dimension-specific draft trust level
$\tau_j^*\in[0,1]$ therefore controls how far each
action dimension is refined:
\begin{equation}
\frac{d x_{\tau,h,j}}{d\tau}
=
\mathbb I[\tau\geq\tau_j^*]\,
v_{\theta,h,j}(\mathbf X_\tau,\tau,o_t,\ell),
\qquad
\tau:1\rightarrow0,
\label{eq:structure_preserving_flow}
\end{equation}
where $\mathbb I[\cdot]$ is the indicator function,
equal to 1 when $\tau\geq\tau_j^*$ and 0 otherwise.
Larger values of $\tau_j^*$ preserve more draft
structure; smaller values allow stronger VLA correction.
Unspecified dimensions $j\in\mathcal F$ use the
full flow with $\tau_j^*=0$.

\mypara{Closed-loop execution.}
DemoPrior uses receding-horizon closed-loop control.
After the initial steps of a generated chunk, the
robot receives a new observation $o_{t+k}$ and
updates the remaining draft.
The remaining trajectory is shifted to start from the
current end-effector position.
The shift decays to zero before the next interaction
point, preserving the planned interaction locations.
The VLA then refines this updated draft to generate
the next action chunk.

\mypara{Implementation details.}
DemoPrior uses the pretrained OpenPI $\pi_0$
backbone~\citep{pi0}, fine-tuned with the
draft-conditioned flow-matching objective.
During training, drafts are constructed from
ground-truth robot trajectories of different
rollouts of the same task, with Gaussian noise
of standard deviation $\sigma=0.1$.
At test time, action drafts are extracted from a
single demonstration video using the spatial transfer
pipeline in Sec.~\ref{sec:skill_transfer}.
Further details on perception, spatial alignment,
geometric transfer, action conversion, training,
flow integration, and robot-specific implementations
are provided in Appendix~\ref{sec:impl}.
\section{Experiment}
\label{sec:experiments}

We evaluate DemoPrior along three dimensions:
\textbf{1)} whether a single demonstration enables the execution
of manipulation tasks unseen during policy training;
\textbf{2)} whether the learned demonstration-to-action policy
generalizes across tasks, scenes, and demonstration sources; and
\textbf{3)} how the action draft and flow refinement contribute
to unseen-task execution.
We conduct experiments on both simulation and real-world UR5 robot.

For demonstration-based methods in simulation, each task is evaluated
using five independently selected demonstrations, with 10 rollouts
per demonstration.
Each rollout uses only one demonstration.
Real-world experiments use 10 trials per setting.
The action draft specifies only 3D translation and gripper or hand
open-close states, with orientation components set to zero.
We set the draft noise level $\sigma=0.1$ and the draft trust level
$\tau^*$ to 0.75 in simulation and 0.70 in real-world experiments.
Demonstrations are provided only at test time, with no
task-specific policy updates on unseen tasks.
Training and implementation details are provided
in Appendices~\ref{sec:ur5}, \ref{sec:cross_source}, \ref{sec:simulation}, and~\ref{sec:impl}.

\begin{table}[t]
    \centering
    \caption{\textbf{Success rate on LIBERO (\%).}
    All methods are trained on a subset of LIBERO-90.
    LIBERO-40 contains disjoint unseen tasks, while
    LIBERO-90 includes seen and held-out unseen tasks.
    DemoPrior, DemoDiffusion, and Task Prior (Open-loop)
    are evaluated with five demonstrations per task
    and 10 rollouts each.
    DemoPrior performs best across all unseen settings.}
    \vspace{-8pt}
    \label{tab:libero_main}
    \scriptsize
    \renewcommand{\arraystretch}{0.95}
    \setlength{\tabcolsep}{2pt}
    \setlength{\aboverulesep}{0.3ex}
    \setlength{\belowrulesep}{0.45ex}

    \begin{tabular*}{\columnwidth}
        {@{\extracolsep{\fill}}lccccc@{}}
        \toprule
        \textbf{Setting}
        & $\pi_0$
        & UniVLA
        & \shortstack{Demo-\\Diffusion}
        & \shortstack{Task\\Prior}
        & \textbf{Ours} \\
        \midrule
        \multicolumn{6}{@{}l}{\textbf{LIBERO-40 (Disjoint Unseen)}} \\
        Spatial
        & 1.0 & 2.0 & 51.8 & 41.8 & \textbf{85.4} \\
        Object
        & 0.0 & 0.0 & 18.0 & 35.0 & \textbf{70.8} \\
        Goal
        & 6.0 & 7.0 & 43.3 & 58.0 & \textbf{62.7} \\
        Long
        & 4.0 & 2.0 & 9.4 & 11.2 & \textbf{18.0} \\
        \textbf{Avg.}
        & 2.8 & 2.8 & 30.6 & 36.5 & \textbf{59.2} \\
        \midrule
        \multicolumn{6}{@{}l}{\textbf{LIBERO-90}} \\
        Seen
        & 85.0 & \textbf{90.0} & 68.1 & 41.6 & 76.2 \\
        Unseen
        & 26.7 & 27.2 & 27.6 & 57.7 & \textbf{76.1} \\
        \bottomrule
    \end{tabular*}
\end{table}

\begin{table*}[b]
    \centering
    \caption{\textbf{Success rate on SimplerEnv (\%).}
    We evaluate four standard SimplerEnv tasks (Official) and five
additional tasks in our custom-built scenes (Additional).
UniVLA serves as a seen-task reference, while all other methods
are evaluated on tasks excluded from policy training.}
    \vspace{-8pt}
    \label{tab:simpler_main}
    \scriptsize
    \renewcommand{\arraystretch}{0.95}
    \setlength{\aboverulesep}{0.3ex}
    \setlength{\belowrulesep}{0.45ex}

    \def\TabFull{%
    \begin{tabular}{@{\hspace{4pt}}l c c | cccccc@{\hspace{4pt}}}
        \toprule
        & & \multicolumn{1}{c|}{\textbf{Official}}
        & \multicolumn{6}{c}{\textbf{Additional Tasks}} \\
        \cmidrule(lr){3-3} \cmidrule(lr){4-9}
        \raisebox{0.65em}[0pt][0pt]{\textbf{Method}}
        & \raisebox{0.65em}[0pt][0pt]{\textbf{Setting}}
        & Avg. $\uparrow$
        & Eggplant-Plate $\uparrow$
        & Eggplant-Towel $\uparrow$
        & Block-Plate $\uparrow$
        & Block-Towel $\uparrow$
        & Block-Stack $\uparrow$
        & Avg. $\uparrow$ \\
        \midrule

        UniVLA
        & Seen & 51.0
        & 62.5 & 50.0 & \textbf{91.7} & \textbf{87.5} & 12.5 & 60.8 \\
        \midrule

        $\pi_0$
        & Unseen & 32.3
        & 54.2 & 37.5 & 37.5 & 37.5 & 16.7 & 36.7 \\
        DemoDiffusion
        & Unseen & 39.6
        & 50.0 & 50.0 & 75.0 & 62.5 & 12.5 & 50.0 \\
        Task Prior (Open-loop)
        & Unseen & 31.9
        & 35.8 & 33.3 & 60.0 & 59.2 & 37.5 & 45.2 \\
        \midrule

        \textbf{DemoPrior (Ours)}
        & Unseen & \textbf{51.2}
        & \textbf{70.0} & \textbf{64.6} & \textbf{73.3} & \textbf{72.5} & \textbf{48.3} & \textbf{65.8} \\
        \bottomrule
    \end{tabular}}

    \setlength{\tabcolsep}{0pt}\setbox0=\hbox{\TabFull}\dimen2=\wd0
    \setlength{\tabcolsep}{1pt}\setbox0=\hbox{\TabFull}\dimen4=\wd0
    \tabcolsep=\dimexpr(\linewidth-\dimen2)/\numexpr(\dimen4-\dimen2)/65536\relax\relax
    \TabFull
\end{table*}

\subsection{Experimental Setup}
\label{sec:exp_setup}

\mypara{LIBERO.}
We evaluate DemoPrior on both LIBERO-40 and
LIBERO-90~\citep{libero}.
For LIBERO-40, we directly evaluate the policy trained
on LIBERO-90 on unseen tasks entirely disjoint from
LIBERO-90, without additional training.
For LIBERO-90, we train on 72 tasks and evaluate on
18 seen tasks from the training split and 18 disjoint
held-out unseen tasks (Appendix~\ref{sec:simulation}).

\mypara{SimplerEnv.}
We fine-tune the policy on Bridge V2~\citep{walke2023bridgedata}
and evaluate on four official and five custom-built additional unseen
tasks in SimplerEnv~\citep{simplerenv}.
UniVLA is reported as a seen-task reference because its
released checkpoint has encountered the Bridge tasks
(Appendix~\ref{sec:simulation}).

\mypara{High-budget LLM reasoning.}
We compare with Claude Opus 5.5~\citep{anthropic2026claudeopus55}
and GPT-6 Astra~\citep{openai2026gpt6astra},
both paired with $\pi_0$, on ten held-out LIBERO-90 tasks
with five trials per task.
Control protocols and reasoning costs are reported in
Appendix~\ref{sec:llm}.

\mypara{Real-world UR5 and cross-source demonstrations.}
We evaluate DemoPrior on a UR5 robot using a policy trained on 333 demonstrations across eight manipulation tasks. The evaluation consists of two parts. First, we compare DemoPrior with baseline methods on four seen and three unseen tasks. DemoPrior and DemoDiffusion use UR5-recorded demonstrations to ensure a consistent demonstration source. Second, we evaluate its generalization across demonstration sources, scenes, and embodiments on three unseen tasks. Besides UR5-recorded videos, we use human, AI-generated, and simulated robot demonstrations. For each unseen task, a single video is used to construct an action draft through semantic correspondence and task-relative 3D motion extraction. The same trained policy executes all tasks without task- or source-specific updates. Each source–task pair is evaluated over ten trials with varied object placements and distractors. A trial succeeds when the object remains at its target. Further details and qualitative results are presented in Appendices~\ref{sec:ur5} and~\ref{sec:cross_source}.

\mypara{Baselines.}
We compare against four baselines.
$\pi_0$ is the language-conditioned VLA backbone without
demonstration input.
UniVLA~\citep{univla} represents video demonstrations
using learned latent actions.
DemoDiffusion~\citep{demodiffusion} uses the same
$\pi_0$ backbone and demonstration-derived information
as DemoPrior, but incorporates the demonstration during
inference-time generation.
Task Prior (Open-loop) directly executes the transferred
action draft without closed-loop refinement
(Appendix~\ref{sec:simulation}).

\subsection{Main Results}
\label{sec:simulation_results}

\mypara{LIBERO.}
Table~\ref{tab:libero_main} first reports results on LIBERO-40, where all
evaluated tasks are excluded from policy training.
DemoPrior achieves 59.2\% average success and consistently outperforms the
baselines across all four task suites, indicating stronger transfer to tasks
outside the training distribution.
On the held-out LIBERO-90 tasks, DemoPrior further reaches 76.1\% and
substantially improves over both the open-loop Task Prior and other baselines.
This result shows that preserving the transferred task structure while
refining it through closed-loop control is important for executing unseen
tasks.
On seen tasks, DemoPrior performs below $\pi_0$ and UniVLA.
This is because DemoPrior learns a general transformation from
video-derived task structure to executable actions, rather than directly
optimizing expert trajectories for individual training tasks.

\mypara{SimplerEnv.}
Table~\ref{tab:simpler_main} evaluates transfer to the WidowX--Bridge domain.
DemoPrior achieves 51.2\% on the official tasks and 65.8\% on the additional
tasks, outperforming all baselines under the unseen-task protocol.
It also matches or exceeds the released UniVLA checkpoint,
despite UniVLA having seen the Bridge tasks during training.
These results indicate that DemoPrior learns a reusable transformation from
demonstration-derived information to executable actions across domains,
rather than one tied to the training tasks or scenes.

\begin{figure*}[t]
    \centering
    \includegraphics[width=1.0\textwidth]{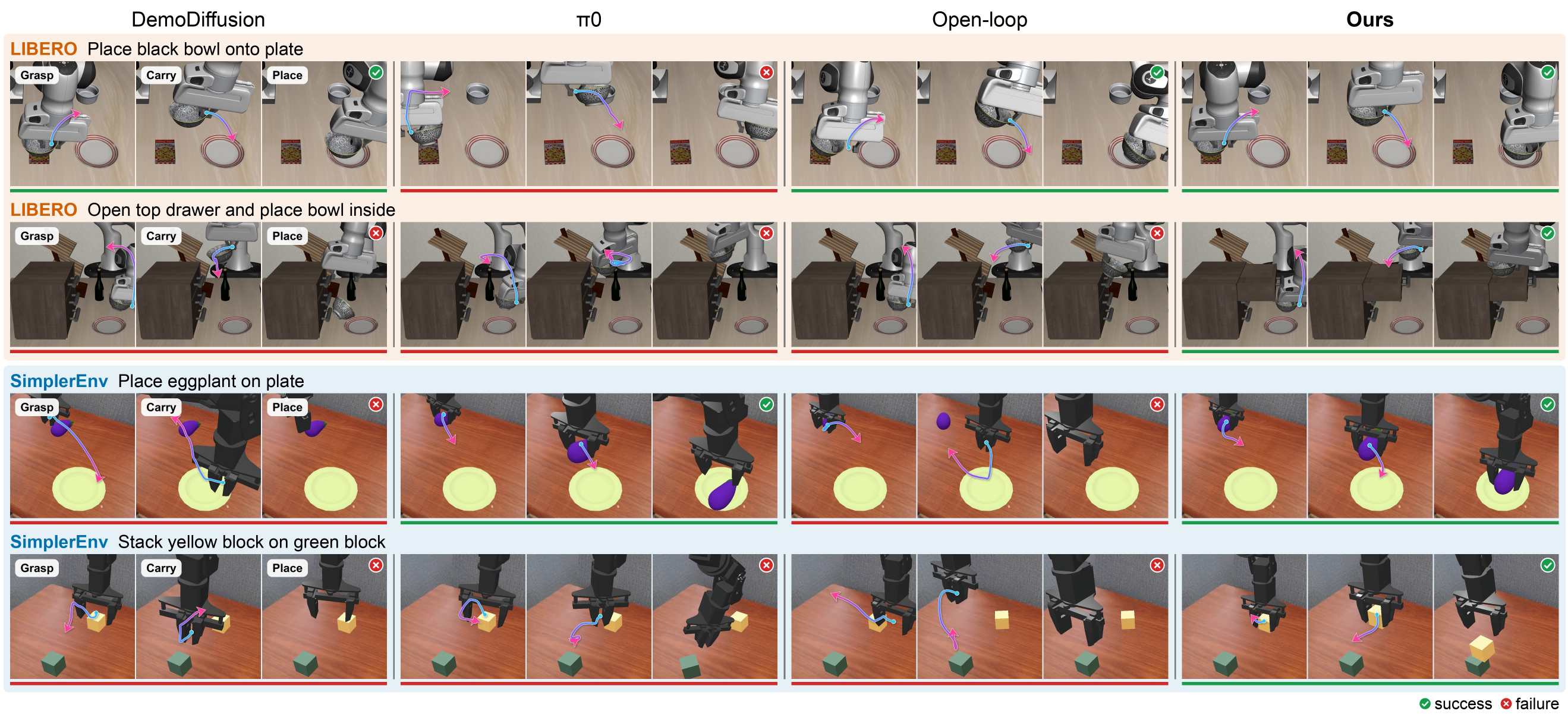}
    \vspace{-20pt}
    \caption{
\textbf{Qualitative results} of DemoPrior and other methods
on LIBERO and SimplerEnv.
Green check marks indicate successful executions, while
red crosses indicate failed executions.
DemoPrior preserves the task-relative spatial structure
extracted from demonstrations, enabling successful execution
of unseen manipulation tasks.
}
    \label{fig:simulation_qualitative}
    \vspace{-3mm}
\end{figure*}

\mypara{Qualitative results.}
Fig.~\ref{fig:simulation_qualitative} compares representative
executions of DemoPrior and baseline methods.
In the multi-stage drawer task, DemoPrior completes both
opening and placement, while the baselines fail to complete
the sequence.
These cases highlight distinct limitations:
$\pi_0$ lacks task-specific structure for unseen tasks,
while DemoDiffusion uses demonstrations to guide test-time
generation without learning a reusable demonstration-to-action
transformation.
Task Prior (Open-loop) preserves demonstrated motion but
lacks the learned manipulation capability to adapt
grasping and placement to the current scene.
In contrast, DemoPrior preserves the intended interaction
sequence while refining each manipulation step through
closed-loop control.
Additional real-world qualitative results across demonstration
sources are provided in Appendix~\ref{sec:cross_source}.

\mypara{Comparison with high-budget LLM reasoning.}
As shown in Table~\ref{tab:unseen_tasks1}, on ten held-out LIBERO-90
tasks, DemoPrior achieves performance comparable to Claude Opus 5.5
+ $\pi_0$ and outperforms GPT-6 Astra + $\pi_0$ using only
a single demonstration.
The LLM-based systems achieve this performance through
repeated reasoning and intervention during execution,
incurring substantial test-time reasoning costs.
In contrast, DemoPrior extracts task-relevant information
from a single demonstration video and requires no iterative
LLM reasoning during execution.
These results show that video-based task transfer can achieve
competitive performance on unseen tasks with substantially
lower test-time reasoning overhead.
Detailed per-task results are provided in Appendix~\ref{sec:llm}.

\begin{table}[t]
    \centering
    \caption{
    \textbf{Comparison with high-budget LLM reasoning.}
   We evaluate on 10 unseen manipulation tasks, with five trials per task.
DemoPrior achieves competitive success rates using a single
demonstration without iterative LLM reasoning.
In contrast, GPT-6 Astra + $\pi_0$ and Claude Opus 5.5 + $\pi_0$
require substantial test-time reasoning and token consumption
to achieve comparable performance.
``--'' indicates methods that do not use LLM reasoning,
and bold indicates the best result among them.
    }
    \vspace{-8pt}
    \label{tab:unseen_tasks1}

    \scriptsize
    \renewcommand{\arraystretch}{0.95}
    \setlength{\aboverulesep}{0.3ex}
    \setlength{\belowrulesep}{0.45ex}

    \def\TabFull{%
    \begin{tabular}{@{\hspace{4pt}}l ccc | cc@{\hspace{4pt}}}
        \toprule
        \textbf{Method}
        & $\pi_0$
        & \begin{tabular}{@{}c@{}}Demo-\\Diffusion\end{tabular}
        & \textbf{Ours}
        & \begin{tabular}{@{}c@{}}GPT-6 Astra\\+ $\pi_0$\end{tabular}
        & \begin{tabular}{@{}c@{}}Claude Opus\\5.5 + $\pi_0$\end{tabular} \\
        \midrule

        Success Rate (\%) $\uparrow$
        & 22.0 & 30.0 & \textbf{72.0}
        & 58.0 & 76.0 \\[1.5pt]

        \begin{tabular}{@{}l@{}}LLM Reasoning Time $\downarrow$\\\end{tabular}
        & -- & -- & --
        & 17.1 min & 21.1 min \\[1.5pt]

        \begin{tabular}{@{}l@{}}Input / Output Tokens $\downarrow$\end{tabular}
        & -- & -- & --
        & 5.1M / 26K & 12.5M / 114K \\
        \bottomrule
    \end{tabular}}

    \setlength{\tabcolsep}{0pt}\setbox0=\hbox{\TabFull}\dimen2=\wd0
    \setlength{\tabcolsep}{1pt}\setbox0=\hbox{\TabFull}\dimen4=\wd0
    \tabcolsep=\dimexpr(\linewidth-\dimen2)/\numexpr(\dimen4-\dimen2)/65536\relax\relax
    \TabFull
    \vspace{-4mm}
\end{table}

\begin{figure*}[t]
    \centering
    \includegraphics[width= 1.0\textwidth]{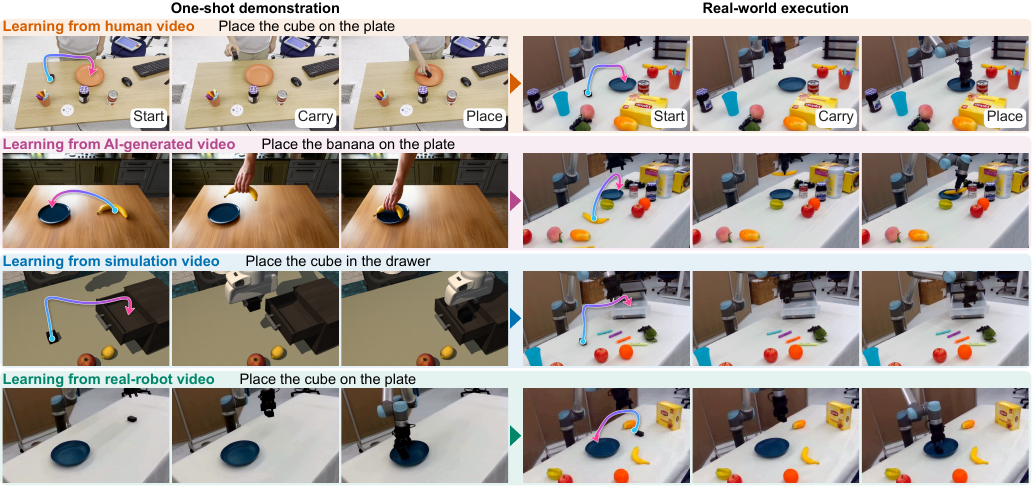}
    \vspace{-8pt}
    \caption{
\textbf{Real-world deployment of DemoPrior.}
Qualitative results on unseen tasks using human, AI-generated,
simulation, and real-robot demonstration videos.
Each row shows representative frames from a single demonstration
(left) and the corresponding real-world execution (right).
Colored curves indicate motion trajectories.
DemoPrior successfully transfers task-relative spatial structure
from different demonstration sources to execute unseen tasks
without task-specific policy updates.
}
    \label{fig:realworld_qualitative}
    \vspace{-3mm}
\end{figure*}

\mypara{Real-world robot results and cross-source transfer.}
As shown in Table~\ref{tab:ur5_main}, DemoPrior achieves 46.7\% on unseen tasks, while $\pi_0$ and DemoDiffusion fail on
all unseen tasks.
This is partly because these baselines do not explicitly learn a reusable
mapping from demonstration-derived task information to executable behavior,
which becomes more challenging under real-world perception and control shifts.
These results demonstrate transfer of video-derived task structure to
real-world execution, including tasks absent from policy training.
Additionally, Table~\ref{tab:ur5_sources} shows that DemoPrior can learn
unseen tasks from all four demonstration sources,
achieving an average success rate of at least 40\%
across the three unseen tasks for each source.
In particular, simulated robot demonstrations match the 46.7\%
success rate of UR5-recorded demonstrations. This is consistent with
DemoPrior relying on task-relevant semantic and spatial structure,
rather than the demonstrator's appearance or background.
Human videos achieve the highest success, potentially because their
coherent lift--transport--place motions provide clear object
trajectories and interaction timing. The lower success with
AI-generated videos may reflect distortions of relative scale and
motion that affect the recovered action draft. DemoPrior does not
require demonstrations to share the embodiment or visual domain of
the execution robot. Instead, it learns to transform task-relative
motion from heterogeneous videos into executable actions.
Fig.~\ref{fig:realworld_qualitative} shows representative transfers
across demonstration sources.

\begin{table}[t]
    \centering
    \caption{
    \textbf{Success rate on real-world UR5 tasks (\%, $\uparrow$).}
    DemoPrior achieves the best overall performance, demonstrating
    that the learned demonstration-to-action transformation enables
    real-world robots to execute tasks not learned during training.
    }
    \label{tab:ur5_main}

    \scriptsize
    \renewcommand{\arraystretch}{0.95}
    \setlength{\aboverulesep}{0.3ex}
    \setlength{\belowrulesep}{0.45ex}
    \setlength{\tabcolsep}{3pt}
    \newcommand{\grp}[1]{\multicolumn{5}{@{\hspace{4pt}}l}{\textit{#1}}}
    \newcommand{\ind}{\hspace{0.8em}}

    \begin{tabular*}{\columnwidth}{@{\hspace{4pt}\extracolsep{\fill}}lcccc@{\hspace{4pt}}}
        \toprule
        \textbf{Task} & $\pi_0$ & UniVLA & DemoDiffusion & \textbf{DemoPrior (Ours)} \\
        \midrule
        \grp{Seen tasks} \\
        \ind Cube-Bowl     & 40.0 & 0.0  & 30.0 & \textbf{60.0} \\
        \ind Banana-Top    & \textbf{30.0} & 0.0 & 20.0 & \textbf{30.0} \\
        \ind Banana-Drawer & 20.0 & 10.0 & \textbf{60.0} & 40.0 \\
        \ind Marker-Plate  & 20.0 & 10.0 & 30.0 & \textbf{60.0} \\
        \cmidrule(lr){1-5}
        \ind Avg.          & 27.5 & 5.0  & 35.0 & \textbf{47.5} \\
        \midrule
        \grp{Unseen tasks} \\
        \ind Cube-Drawer   & 0.0 & 10.0 & 0.0 & \textbf{40.0} \\
        \ind Banana-Plate  & 0.0 & 10.0 & 0.0 & \textbf{60.0} \\
        \ind Cube-Plate    & 0.0 & 0.0  & 0.0 & \textbf{40.0} \\
        \cmidrule(lr){1-5}
        \ind Avg.          & 0.0 & 6.7  & 0.0 & \textbf{46.7} \\
        \bottomrule
    \end{tabular*}
    \vspace{-3mm}
\end{table}

\begin{table}[t]
    \centering
    \caption{
    \textbf{Real-world learning of unseen tasks from different demonstration video sources.}
    We evaluate DemoPrior using human, AI-generated,
    simulation, and real robot videos as demonstrations.
    DemoPrior learns unseen tasks from all four demonstration
    sources, achieving an average success rate of at least
    40\% for each source.
    }
    \vspace{-8pt}
    \label{tab:ur5_sources}
    \scriptsize
    \renewcommand{\arraystretch}{0.95}
    \setlength{\aboverulesep}{0.3ex}
    \setlength{\belowrulesep}{0.45ex}

    \def\TabFull{%
    \begin{tabular}{@{\hspace{4pt}}l cccc@{\hspace{4pt}}}
        \toprule
        \textbf{Demonstration Source}
        & Cube-Drawer $\uparrow$
        & Banana-Plate $\uparrow$
        & Cube-Plate $\uparrow$
        & Avg. $\uparrow$ \\
        \midrule

        Real robot video
        & 40.0 & 60.0 & 40.0 & 46.7 \\
        Human video
        & 60.0 & 60.0 & 70.0 & 63.3 \\
        AI-generated video
        & 30.0 & 50.0 & 40.0 & 40.0 \\
        Simulation video
        & 30.0 & 50.0 & 60.0 & 46.7 \\
        \bottomrule
    \end{tabular}}

    \setlength{\tabcolsep}{0pt}\setbox0=\hbox{\TabFull}\dimen2=\wd0
    \setlength{\tabcolsep}{1pt}\setbox0=\hbox{\TabFull}\dimen4=\wd0
    \tabcolsep=\dimexpr(\linewidth-\dimen2)/\numexpr(\dimen4-\dimen2)/65536\relax\relax
    \TabFull
    \vspace{-3mm}
\end{table}

\begin{figure}[t]
    \centering
    \begin{subfigure}[b]{0.49\columnwidth}
        \centering
        \includegraphics[width=\linewidth]{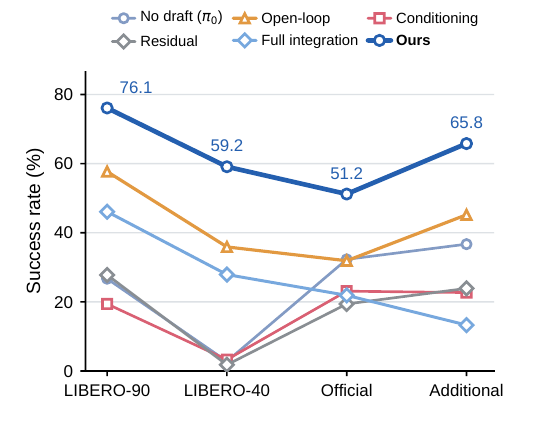}
        \caption{Action draft usage}
        \label{fig:draft_usage}
    \end{subfigure}
    \hfill
    \begin{subfigure}[b]{0.49\columnwidth}
        \centering
        \includegraphics[width=\linewidth]{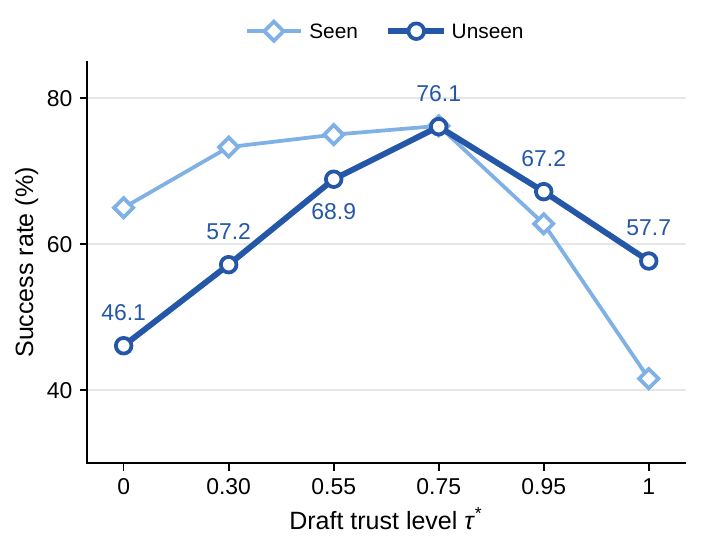}
        \caption{Draft trust level $\tau^{*}$}
        \label{fig:ablation_tau}
    \end{subfigure}
    \vspace{-1mm}
    \caption{
    \textbf{Ablation study on action draft usage and the draft trust level $\tau^{*}$.}
    (a) Success rates on LIBERO-90 unseen tasks, LIBERO-40, and the
    Official and Additional tasks of SimplerEnv.
    Using the action draft as the flow source with partial integration (ours)
    performs best across all settings.
    (b) Success rates on LIBERO-90 tasks, where
    the final action retains no draft component at $\tau^{*}=0$ and
    equals the draft at $\tau^{*}=1$ (Open-loop).
    }
    \label{fig:ablation}
    \vspace{-2mm}
\end{figure}

\subsection{Ablation Study}
\label{sec:ablation_study}

\noindent\textbf{Action draft usage.}
We compare different ways of incorporating the
demonstration-derived action draft into action generation
(Fig.~\ref{fig:draft_usage}).
Without the draft (\textit{No draft}), the base $\pi_0$
generates actions from Gaussian noise and lacks
demonstration guidance.
Directly executing the draft (\textit{Open-loop})
preserves the demonstrated motion but cannot correct
grasping and placement errors during execution.
Using the draft as an auxiliary input (\textit{Conditioning})
or as an additive action correction (\textit{Residual})
provides only limited improvements.
In contrast, using the draft as the \textit{flow source}
allows the VLA to refine demonstrated motion into
executable actions.
Full integration to $\tau=0$ can overwrite useful
task-specific structure, while \textit{Partial integration}
retains this structure and achieves the best performance
across all settings.

\mypara{Draft trust level.}
We further study the effect of the draft trust level $\tau^*$ on
LIBERO-90 (Fig.~5b; Appendix~\ref{sec:additional}).
At $\tau^*=0$, the flow fully refines the draft, whereas $\tau^*=1$
corresponds to direct draft execution.
Both seen and unseen tasks achieve their best performance at
$\tau^*=0.75$, but unseen tasks benefit substantially more as $\tau^*$
increases from 0 to 0.75.
This difference reflects their reliance on demonstration information:
seen tasks can draw on behaviors learned during training, while unseen
tasks depend more strongly on the semantic and spatial structure
provided by the demonstration.
Performance decreases for both at $\tau^*=1$, as the unrefined draft
cannot adapt to execution conditions.
Thus, the draft provides task-specific structure, while the VLA adapts
it into executable actions.

\section{Conclusion}

We introduced DemoPrior, a one-shot video-to-action framework that enables pretrained VLAs to execute unseen manipulation tasks. DemoPrior transfers semantic and task-relative spatial structure from demonstrations into robot action space, where a flow-based VLA refines it into executable actions without task-specific updates.
Experiments in simulation and on a real-world robot demonstrate DemoPrior's generalization to unseen tasks and scenes. Across robot-recorded, human, AI-generated, and simulation demonstrations, DemoPrior achieves at least 40\% average success on real-world unseen tasks, highlighting its ability to transfer task knowledge across different embodiments and visual environments.

\section*{Acknowledgments}
The authors acknowledge the University of Virginia School of Engineering \& Applied Science and the Department of Mechanical and Aerospace Engineering at the University of Virginia for startup support. X.Z. also acknowledges the UVA Comprehensive Cancer Center Accelerating Innovation Fund.

\section*{LLM Usage Statement}
We used Claude and ChatGPT to assist with literature search, coding, and editing the manuscript language for clarity and readability. AI-generated videos were used as demonstration inputs to evaluate our method, while Claude and GPT-6 Astra were used in baseline comparisons. All AI-assisted content was independently reviewed and verified by at least two authors to ensure accuracy and consistency with the intended scientific content. The authors take full responsibility for the final manuscript and reported results.

\makeatletter
\newcounter{bibcnt}
\def\bibbreakat{44}
\let\orig@bibitem\bibitem
\renewcommand{\bibitem}{\stepcounter{bibcnt}%
  \ifnum\value{bibcnt}=\bibbreakat\relax\vfill\eject\fi\orig@bibitem}
\makeatother
{
    \small
    \bibliographystyle{ieeenat_fullname}
    \bibliography{main}

@preamble{ "\providecommand{\noopsort}[1]{}" }

@String(ECCV= {Eur. Conf. Comput. Vis.})

@String(ECCV  = {ECCV})

@INPROCEEDINGS{rt1,
    AUTHOR    = {Anthony Brohan AND Noah Brown AND Justice Carbajal AND Yevgen Chebotar AND Joseph Dabis AND Chelsea Finn AND Keerthana Gopalakrishnan AND Karol Hausman AND Alexander Herzog AND Jasmine Hsu AND Julian Ibarz AND Brian Ichter AND Alex Irpan AND Tomas Jackson AND Sally Jesmonth AND Nikhil Joshi AND Ryan Julian AND Dmitry Kalashnikov AND Yuheng Kuang AND Isabel Leal AND Kuang-Huei Lee AND Sergey Levine AND Yao Lu AND Utsav Malla AND Deeksha Manjunath AND Igor Mordatch AND Ofir Nachum AND Carolina Parada AND Jodilyn Peralta AND Emily Perez AND Karl Pertsch AND Jornell Quiambao AND Kanishka Rao AND Michael S Ryoo AND Grecia Salazar AND Pannag R Sanketi AND Kevin Sayed AND Jaspiar Singh AND Sumedh Sontakke AND Austin Stone AND Clayton Tan AND Huong Tran AND Vincent Vanhoucke AND Steve Vega AND Quan H Vuong AND Fei Xia AND Ted Xiao AND Peng Xu AND Sichun Xu AND Tianhe Yu AND Brianna Zitkovich},
    TITLE     = {{RT-1: Robotics Transformer for Real-World Control at Scale}},
    BOOKTITLE = {Proceedings of Robotics: Science and Systems},
    YEAR      = {2023},
    ADDRESS   = {Daegu, Republic of Korea},
    MONTH     = {July},
}

@INPROCEEDINGS{octo, 
    AUTHOR    = {Dibya Ghosh AND Homer Rich Walke AND Karl Pertsch AND Kevin Black AND Oier Mees AND Sudeep Dasari AND Joey Hejna AND Tobias Kreiman AND Charles Xu AND Jianlan Luo AND You Liang Tan AND Lawrence Yunliang Chen AND Quan Vuong AND Ted Xiao AND Pannag R Sanketi AND Dorsa Sadigh AND Chelsea Finn AND Sergey Levine}, 
    TITLE     = {{Octo: An Open-Source Generalist Robot Policy}}, 
    BOOKTITLE = {Proceedings of Robotics: Science and Systems}, 
    YEAR      = {2024}, 
    ADDRESS   = {Delft, Netherlands}, 
    MONTH     = {July}, 
}

@InProceedings{rt2,
  title = {RT-2: Vision-Language-Action Models Transfer Web Knowledge to Robotic Control},
  author = {Zitkovich, Brianna and Yu, Tianhe and Xu, Sichun and Xu, Peng and Xiao, Ted and Xia, Fei and Wu, Jialin and Wohlhart, Paul and Welker, Stefan and Wahid, Ayzaan and Vuong, Quan and Vanhoucke, Vincent and Tran, Huong and Soricut, Radu and Singh, Anikait and Singh, Jaspiar and Sermanet, Pierre and Sanketi, Pannag R. and Salazar, Grecia and Ryoo, Michael S. and Reymann, Krista and Rao, Kanishka and Pertsch, Karl and Mordatch, Igor and Michalewski, Henryk and Lu, Yao and Levine, Sergey and Lee, Lisa and Lee, Tsang-Wei Edward and Leal, Isabel and Kuang, Yuheng and Kalashnikov, Dmitry and Julian, Ryan and Joshi, Nikhil J. and Irpan, Alex and Ichter, Brian and Hsu, Jasmine and Herzog, Alexander and Hausman, Karol and Gopalakrishnan, Keerthana and Fu, Chuyuan and Florence, Pete and Finn, Chelsea and Dubey, Kumar Avinava and Driess, Danny and Ding, Tianli and Choromanski, Krzysztof Marcin and Chen, Xi and Chebotar, Yevgen and Carbajal, Justice and Brown, Noah and Brohan, Anthony and Arenas, Montserrat Gonzalez and Han, Kehang},
  booktitle = {Proceedings of The 7th Conference on Robot Learning},
  pages = {2165--2183},
  year = {2023},
  editor = {Tan, Jie and Toussaint, Marc and Darvish, Kourosh},
  volume = {229},
  series = {Proceedings of Machine Learning Research},
  month = {06--09 Nov},
  publisher = {PMLR},
}

@InProceedings{openvla,
  title = 	 {OpenVLA: An Open-Source Vision-Language-Action Model},
  author =       {Kim, Moo Jin and Pertsch, Karl and Karamcheti, Siddharth and Xiao, Ted and Balakrishna, Ashwin and Nair, Suraj and Rafailov, Rafael and Foster, Ethan P and Sanketi, Pannag R and Vuong, Quan and Kollar, Thomas and Burchfiel, Benjamin and Tedrake, Russ and Sadigh, Dorsa and Levine, Sergey and Liang, Percy and Finn, Chelsea},
  booktitle = 	 {Proceedings of The 8th Conference on Robot Learning},
  pages = 	 {2679--2713},
  year = 	 {2025},
  editor = 	 {Agrawal, Pulkit and Kroemer, Oliver and Burgard, Wolfram},
  volume = 	 {270},
  series = 	 {Proceedings of Machine Learning Research},
  month = 	 {06--09 Nov},
  publisher =    {PMLR}
}

@inproceedings{roboflamingo,
 author = {Li, Xinghang and Liu, Minghuan and Zhang, Hanbo and Yu, Cunjun and Xu, Jie and Wu, Hongtao and Cheang, Chilam and Jing, Ya and Zhang, Weinan and Liu, Huaping and Li, Hang and Kong, Tao},
 booktitle = {International Conference on Learning Representations},
 editor = {B. Kim and Y. Yue and S. Chaudhuri and K. Fragkiadaki and M. Khan and Y. Sun},
 pages = {26703--26721},
 title = {Vision-Language Foundation Models as Effective Robot Imitators},
 volume = {2024},
 year = {2024}
}

@InProceedings{ricl,
  title = 	 {RICL:  Adding In-Context Adaptability to Pre-Trained Vision-Language-Action Models},
  author =       {Sridhar, Kaustubh and Dutta, Souradeep and Jayaraman, Dinesh and Lee, Insup},
  booktitle = 	 {Proceedings of The 9th Conference on Robot Learning},
  pages = 	 {5022--5038},
  year = 	 {2025},
  editor = 	 {Lim, Joseph and Song, Shuran and Park, Hae-Won},
  volume = 	 {305},
  series = 	 {Proceedings of Machine Learning Research},
  month = 	 {27--30 Sep},
  publisher =    {PMLR}
}

@misc{mosvla,
  title = {MoS-VLA: A Vision-Language-Action Model with One-Shot Skill Adaptation},
  author = {Ruihan Zhao and Tyler Ingebrand and Sandeep Chinchali and Ufuk Topcu},
  year = {2025},
  eprint = {2510.16617},
  archivePrefix = {arXiv},
  primaryClass = {cs.RO},
}

@InProceedings{robotseerobotdo,
  title = {Robot See Robot Do: Imitating Articulated Object Manipulation with Monocular 4D Reconstruction},
  author = {Kerr, Justin and Kim, Chung Min and Wu, Mingxuan and Yi, Brent and Wang, Qianqian and Goldberg, Ken and Kanazawa, Angjoo},
  booktitle = {Proceedings of The 8th Conference on Robot Learning},
  pages = {587--603},
  year = {2025},
  editor = {Agrawal, Pulkit and Kroemer, Oliver and Burgard, Wolfram},
  volume = {270},
  series = {Proceedings of Machine Learning Research},
  month = {06--09 Nov},
  publisher = {PMLR}
}

@inproceedings{track2act,
  author    = {Homanga Bharadhwaj and Roozbeh Mottaghi and Abhinav Gupta and Shubham Tulsiani},
  title     = {Track2Act: Predicting Point Tracks from Internet Videos enables Generalizable Robot Manipulation},
  booktitle = {European Conference on Computer Vision (ECCV)},
  year      = {2024}
}

@INPROCEEDINGS{atm,
    AUTHOR    = {Chuan Wen AND Xingyu Lin AND John Ian Reyes So AND Kai Chen AND Qi Dou AND Yang Gao AND Pieter Abbeel},
    TITLE     = {{Any-point Trajectory Modeling for Policy Learning}},
    BOOKTITLE = {Proceedings of Robotics: Science and Systems},
    YEAR      = {2024},
    ADDRESS   = {Delft, Netherlands},
    MONTH     = {July},
}

@InProceedings{okami,
  title = 	 {OKAMI: Teaching Humanoid Robots Manipulation Skills through Single Video Imitation},
  author =       {Li, Jinhan and Zhu, Yifeng and Xie, Yuqi and Jiang, Zhenyu and Seo, Mingyo and Pavlakos, Georgios and Zhu, Yuke},
  booktitle = 	 {Proceedings of The 8th Conference on Robot Learning},
  pages = 	 {299--317},
  year = 	 {2025},
  editor = 	 {Agrawal, Pulkit and Kroemer, Oliver and Burgard, Wolfram},
  volume = 	 {270},
  series = 	 {Proceedings of Machine Learning Research},
  month = 	 {06--09 Nov},
  publisher =    {PMLR},
}

@InProceedings{mimicfunc,
  title = {MimicFunc: Imitating Tool Manipulation from a Single Human Video via Functional Correspondence},
  author = {Tang, Chao and Xiao, Anxing and Deng, Yuhong and Hu, Tianrun and Dong, Wenlong and Zhang, Hanbo and Hsu, David and Zhang, Hong},
  booktitle = {Proceedings of The 9th Conference on Robot Learning},
  pages = {4473--4492},
  year = {2025},
  editor = {Lim, Joseph and Song, Shuran and Park, Hae-Won},
  volume = {305},
  series = {Proceedings of Machine Learning Research},
  month = {27--30 Sep},
  publisher = {PMLR}
}

@inproceedings{demodiffusion,
  title={DemoDiffusion: One-Shot Human Imitation using pre-trained Diffusion Policy},
  author={Park, Sungjae and Bharadhwaj, Homanga and Tulsiani, Shubham},
  booktitle={International Conference on Robotics and Automation (ICRA)},
  year={2026},
}

@misc{vivla,
      title={See Once, Then Act: Vision-Language-Action Model with Task Learning from One-Shot Video Demonstrations},
      author={Guangyan Chen and Meiling Wang and Qi Shao and Zichen Zhou and Weixin Mao and Te Cui and Minzhao Zhu and Yinan Deng and Luojie Yang and Zhanqi Zhang and Yi Yang and Hua Chen and Yufeng Yue},
      year={2025},
      eprint={2512.07582},
      archivePrefix={arXiv},
      primaryClass={cs.RO},
}

@misc{seetraceact,
      title={SeeTraceAct: Visibility-Aware Latent Planning from Cross-Embodiment Demonstration Videos},
      author={Jaehyeon Son and Junhyun Kim and Kyle Kam and Jeremiah Coholich and Seok Joon Kim and Jinhoo Kim and Chris Dongjoo Kim and Jaemin Cho and Dieter Fox and Zsolt Kira},
      year={2026},
      eprint={2606.02745},
      archivePrefix={arXiv},
      primaryClass={cs.RO},
}

@misc{wamttt,
      title={WAM-TTT: Steering World-Action Models by Watching Human Play at Test Time},
      author={Yusen Feng and Bingchen Han and Jiangran Lyu and Kai Liu and Yixin Zheng and Yuxuan Wan and Weiheng Liu and Sun Han and Ruiqin Li and Yulong Zhang and Fangfu Liu and Xuesong Shi and Libin Liu and Yizhou Wang and Zhizheng Zhang and He Wang},
      year={2026},
      eprint={2607.06988},
      archivePrefix={arXiv},
      primaryClass={cs.RO},
}

@InProceedings{xskill,
  title = {XSkill: Cross Embodiment Skill Discovery},
  author = {Xu, Mengda and Xu, Zhenjia and Chi, Cheng and Veloso, Manuela and Song, Shuran},
  booktitle = {Proceedings of The 7th Conference on Robot Learning},
  pages = {3536--3555},
  year = {2023},
  editor = {Tan, Jie and Toussaint, Marc and Darvish, Kourosh},
  volume = {229},
  series = {Proceedings of Machine Learning Research},
  month = {06--09 Nov},
  publisher = {PMLR}
}

@InProceedings{uniskill,
  title = {UniSkill: Imitating Human Videos via Cross-Embodiment Skill Representations},
  author = {Kim, Hanjung and Kang, Jaehyun and Kang, Hyolim and Cho, Meedeum and Kim, Seon Joo and Lee, Youngwoon},
  booktitle = {Proceedings of The 9th Conference on Robot Learning},
  pages = {4269--4294},
  year = {2025},
  editor = {Lim, Joseph and Song, Shuran and Park, Hae-Won},
  volume = {305},
  series = {Proceedings of Machine Learning Research},
  month = {27--30 Sep},
  publisher = {PMLR}
}

@inproceedings{lapa,
 author = {Ye, Seonghyeon and Jang, Joel and Jeon, Byeongguk and Joo, Se June and Yang, Jianwei and Peng, Baolin and Mandlekar, Ajay and Tan, Reuben and Chao, Yu-Wei and Lin, Bill Yuchen and Liden, Lars and Lee, Kimin  and Gao, Jianfeng and Zettlemoyer, Luke and Fox, Dieter and Seo, Minjoon},
 booktitle = {International Conference on Learning Representations},
 editor = {Y. Yue and A. Garg and N. Peng and F. Sha and R. Yu},
 pages = {28213--28239},
 title = {Latent Action Pretraining from Videos},
 volume = {2025},
 year = {2025}
}

@InProceedings{im2flow2act,
  title = {Flow as the Cross-domain Manipulation Interface},
  author = {Xu, Mengda and Xu, Zhenjia and Xu, Yinghao and Chi, Cheng and Wetzstein, Gordon and Veloso, Manuela and Song, Shuran},
  booktitle = {Proceedings of The 8th Conference on Robot Learning},
  pages = {2475--2499},
  year = {2025},
  editor = {Agrawal, Pulkit and Kroemer, Oliver and Burgard, Wolfram},
  volume = {270},
  series = {Proceedings of Machine Learning Research},
  month = {06--09 Nov},
  publisher = {PMLR}
}

@INPROCEEDINGS{pi0,
    AUTHOR    = {Kevin Black AND Noah Brown AND Danny Driess AND Adnan Esmail AND Michael Robert Equi AND Chelsea Finn AND Niccolo Fusai AND Lachy Groom AND Karol Hausman AND Brian Ichter AND Szymon Jakubczak AND Tim Jones AND Liyiming Ke AND Sergey Levine AND Adrian Li-Bell AND Mohith Mothukuri AND Suraj Nair AND Karl Pertsch AND Lucy Xiaoyang Shi AND Laura Smith AND James Tanner AND Quan Vuong AND Anna Walling AND Haohuan Wang AND Ury Zhilinsky},
    TITLE     = {{$\pi_0$: A Vision-Language-Action Flow Model for General Robot Control}},
    BOOKTITLE = {Proceedings of Robotics: Science and Systems},
    YEAR      = {2025},
    ADDRESS   = {LosAngeles, CA, USA},
    MONTH     = {June},
}

@misc{flowmatching,
      title={Flow Matching for Generative Modeling}, 
      author={Yaron Lipman and Ricky T. Q. Chen and Heli Ben-Hamu and Maximilian Nickel and Matt Le},
      year={2023},
      eprint={2210.02747},
      archivePrefix={arXiv},
      primaryClass={cs.LG},
}

@inproceedings{libero,
 author = {Liu, Bo and Zhu, Yifeng and Gao, Chongkai and Feng, Yihao and Liu, Qiang and Zhu, Yuke and Stone, Peter},
 booktitle = {Advances in Neural Information Processing Systems},
 editor = {A. Oh and T. Naumann and A. Globerson and K. Saenko and M. Hardt and S. Levine},
 pages = {44776--44791},
 publisher = {Curran Associates, Inc.},
 title = {LIBERO: Benchmarking Knowledge Transfer for Lifelong Robot Learning},
 volume = {36},
 year = {2023}
}

@InProceedings{simplerenv,
  title = {Evaluating Real-World Robot Manipulation Policies in Simulation},
  author = {Li, Xuanlin and Hsu, Kyle and Gu, Jiayuan and Mees, Oier and Pertsch, Karl and Walke, Homer Rich and Fu, Chuyuan and Lunawat, Ishikaa and Sieh, Isabel and Kirmani, Sean and Levine, Sergey and Wu, Jiajun and Finn, Chelsea and Su, Hao and Vuong, Quan and Xiao, Ted},
  booktitle = {Proceedings of The 8th Conference on Robot Learning},
  pages = {3705--3728},
  year = {2025},
  editor = {Agrawal, Pulkit and Kroemer, Oliver and Burgard, Wolfram},
  volume = {270},
  series = {Proceedings of Machine Learning Research},
  month = {06--09 Nov},
  publisher = {PMLR}
}

@INPROCEEDINGS{yu2018daml,
    AUTHOR    = {Tianhe Yu AND Chelsea Finn AND Sudeep Dasari AND Annie Xie AND Tianhao Zhang AND Pieter Abbeel AND Sergey Levine},
    TITLE     = {One-Shot Imitation from Observing Humans via Domain-Adaptive Meta-Learning},
    BOOKTITLE = {Proceedings of Robotics: Science and Systems},
    YEAR      = {2018},
    ADDRESS   = {Pittsburgh, Pennsylvania},
    MONTH     = {June},
}

@InProceedings{dasari2021transformers,
  title = {Transformers for One-Shot Visual Imitation},
  author = {Dasari, Sudeep and Gupta, Abhinav},
  booktitle = {Proceedings of the 2020 Conference on Robot Learning},
  pages = {2071--2084},
  year = {2021},
  editor = {Kober, Jens and Ramos, Fabio and Tomlin, Claire},
  volume = {155},
  series = {Proceedings of Machine Learning Research},
  month = {16--18 Nov},
  publisher = {PMLR}
}

@InProceedings{r3m,
  title = {R3M: A Universal Visual Representation for Robot Manipulation},
  author = {Nair, Suraj and Rajeswaran, Aravind and Kumar, Vikash and Finn, Chelsea and Gupta, Abhinav},
  booktitle = {Proceedings of The 6th Conference on Robot Learning},
  pages = {892--909},
  year = {2023},
  editor = {Liu, Karen and Kulic, Dana and Ichnowski, Jeff},
  volume = {205},
  series = {Proceedings of Machine Learning Research},
  month = {14--18 Dec},
  publisher = {PMLR}
}

@article{shao2021concept2robot,
author = {Lin Shao and Toki Migimatsu and Qiang Zhang and Karen Yang and Jeannette Bohg},
title ={Concept2Robot: Learning manipulation concepts from instructions and human demonstrations},

journal = {The International Journal of Robotics Research},
volume = {40},
number = {12-14},
pages = {1419-1434},
year = {2021},
}

@inproceedings{avdc,
 author = {Ko, Po-Chen and Mao, Jiayuan and Du, Yilun and Sun, Shao-Hua and Tenenbaum, Joshua B},
 booktitle = {International Conference on Learning Representations},
 editor = {B. Kim and Y. Yue and S. Chaudhuri and K. Fragkiadaki and M. Khan and Y. Sun},
 pages = {40938--40958},
 title = {Learning to Act from Actionless Videos through Dense Correspondences},
 volume = {2024},
 year = {2024}
}

@misc{smolvla,
      title={SmolVLA: A Vision-Language-Action Model for Affordable and Efficient Robotics},
      author={Mustafa Shukor and Dana Aubakirova and Francesco Capuano and Pepijn Kooijmans and Steven Palma and Adil Zouitine and Michel Aractingi and Caroline Pascal and Martino Russi and Andres Marafioti and Simon Alibert and Matthieu Cord and Thomas Wolf and Remi Cadene},
      year={2025},
      eprint={2506.01844},
      archivePrefix={arXiv},
      primaryClass={cs.LG},
}

@InProceedings{flower,
  title = {FLOWER: Democratizing Generalist Robot Policies with Efficient Vision-Language-Flow Models},
  author = {Reuss, Moritz and Zhou, Hongyi and R\"{u}hle, Marcel and Ya\u{g}murlu, \"{O}mer Erdin\c{c} and Otto, Fabian and Lioutikov, Rudolf},
  booktitle = {Proceedings of The 9th Conference on Robot Learning},
  pages = {3736--3761},
  year = {2025},
  editor = {Lim, Joseph and Song, Shuran and Park, Hae-Won},
  volume = {305},
  series = {Proceedings of Machine Learning Research},
  month = {27--30 Sep},
  publisher = {PMLR}
}

@article{argall2009survey,
title = {A survey of robot learning from demonstration},
journal = {Robotics and Autonomous Systems},
volume = {57},
number = {5},
pages = {469-483},
year = {2009},
issn = {0921-8890},
author = {Brenna D. Argall and Sonia Chernova and Manuela Veloso and Brett Browning}
}

@inproceedings{duan2017oneshot,
 author = {Duan, Yan and Andrychowicz, Marcin and Stadie, Bradly and Jonathan Ho, OpenAI and Schneider, Jonas and Sutskever, Ilya and Abbeel, Pieter and Zaremba, Wojciech},
 booktitle = {Advances in Neural Information Processing Systems},
 editor = {I. Guyon and U. Von Luxburg and S. Bengio and H. Wallach and R. Fergus and S. Vishwanathan and R. Garnett},
 pages = {},
 publisher = {Curran Associates, Inc.},
 title = {One-Shot Imitation Learning},
 volume = {30},
 year = {2017}
}

@InProceedings{finn2017oneshotvisual,
  title = {One-Shot Visual Imitation Learning via Meta-Learning},
  author = {Finn, Chelsea and Yu, Tianhe and Zhang, Tianhao and Abbeel, Pieter and Levine, Sergey},
  booktitle = {Proceedings of the 1st Annual Conference on Robot Learning},
  pages = {357--368},
  year = {2017},
  editor = {Levine, Sergey and Vanhoucke, Vincent and Goldberg, Ken},
  volume = {78},
  series = {Proceedings of Machine Learning Research},
  month = {13--15 Nov},
  publisher = {PMLR}
}

@InProceedings{pi05,
  title = {$\pi_{0.5}$: a Vision-Language-Action Model with Open-World Generalization},
  author = {Black, Kevin and Brown, Noah and Darpinian, James and Dhabalia, Karan and Driess, Danny and Esmail, Adnan and Equi, Michael Robert and Finn, Chelsea and Fusai, Niccolo and Galliker, Manuel Y. and Ghosh, Dibya and Groom, Lachy and Hausman, Karol and ichter, brian and Jakubczak, Szymon and Jones, Tim and Ke, Liyiming and LeBlanc, Devin and Levine, Sergey and Li-Bell, Adrian and Mothukuri, Mohith and Nair, Suraj and Pertsch, Karl and Ren, Allen Z. and Shi, Lucy Xiaoyang and Smith, Laura and Springenberg, Jost Tobias and Stachowicz, Kyle and Tanner, James and Vuong, Quan and Walke, Homer and Walling, Anna and Wang, Haohuan and Yu, Lili and Zhilinsky, Ury},
  booktitle = {Proceedings of The 9th Conference on Robot Learning},
  pages = {17--40},
  year = {2025},
  editor = {Lim, Joseph and Song, Shuran and Park, Hae-Won},
  volume = {305},
  series = {Proceedings of Machine Learning Research},
  month = {27--30 Sep},
  publisher = {PMLR}
}

@inproceedings{vip,
title={{VIP}: Towards Universal Visual Reward and Representation via Value-Implicit Pre-Training},
author={Yecheng Jason Ma and Shagun Sodhani and Dinesh Jayaraman and Osbert Bastani and Vikash Kumar and Amy Zhang},
booktitle={The Eleventh International Conference on Learning Representations },
year={2023},
}

@INPROCEEDINGS{univla,
    AUTHOR    = {Qingwen Bu AND Yanting Yang AND Jisong Cai AND Shenyuan Gao AND Guanghui Ren AND Maoqing Yao AND Ping Luo AND Hongyang Li},
    TITLE     = {{Learning to Act Anywhere with Task-centric Latent Actions}},
    BOOKTITLE = {Proceedings of Robotics: Science and Systems},
    YEAR      = {2025},
    ADDRESS   = {LosAngeles, CA, USA},
    MONTH     = {June},
}

@inproceedings{tcn,
  author = {Sermanet, Pierre and Lynch, Corey and Chebotar, Yevgen and
            Hsu, Jasmine and Jang, Eric and Schaal, Stefan and Levine, Sergey},
  title = {Time-Contrastive Networks: Self-Supervised Learning from Video},
  booktitle = {2018 IEEE International Conference on Robotics and Automation (ICRA)},
  year = {2018},
  pages = {1134--1141},
  publisher = {IEEE},
}

@inproceedings{liv,
  author = {Ma, Yecheng Jason and Kumar, Vikash and Zhang, Amy and
            Bastani, Osbert and Jayaraman, Dinesh},
  title = {{LIV}: Language-Image Representations and Rewards for Robotic Control},
  booktitle = {Proceedings of the 40th International Conference on Machine Learning},
  year = {2023},
  volume = {202},
  series = {Proceedings of Machine Learning Research},
  pages = {23301--23320},
  publisher = {PMLR},
}

@inproceedings{roboclip,
 author = {Sontakke, Sumedh and Zhang, Jesse and Arnold, S\'{e}b and Pertsch, Karl and B\i y\i k, Erdem and Sadigh, Dorsa and Finn, Chelsea and Itti, Laurent},
 booktitle = {Advances in Neural Information Processing Systems},
 editor = {A. Oh and T. Naumann and A. Globerson and K. Saenko and M. Hardt and S. Levine},
 pages = {55681--55693},
 publisher = {Curran Associates, Inc.},
 title = {RoboCLIP: One Demonstration is Enough to Learn Robot Policies},
 volume = {36},
 year = {2023}
}

@article{orion,
  title={Vision-based manipulation from single human video with open-world object graphs},
  author={Zhu, Yifeng and Lim, Arisrei and Stone, Peter and Zhu, Yuke},
  journal={Autonomous Robots},
  volume={50},
  number={2},
  pages={27},
  year={2026},
  publisher={Springer}
}

@article{functo,
  title={FUNCTO: Function-Centric One-Shot Imitation Learning for Tool Manipulation},
  author={Tang, Chao and Xiao, Anxing and Deng, Yuhong and Hu, Tianrun and Dong, Wenlong and Zhang, Hanbo and Hsu, David and Zhang, Hong},
  journal={arXiv preprint arXiv:2502.11744},
  year={2025}
}

@inproceedings{sam2,
 author = {Ravi, Nikhila and Gabeur, Valentin and Hu, Yuan-Ting and Hu, Ronghang and Ryali, Chaitanya and Ma, Tengyu and Khedr, Haitham and R\"{a}dle, Roman and Rolland, Chloe and Gustafson, Laura and Mintun, Eric and Pan, Junting and Alwala, Kalyan Vasudev and Carion, Nicolas and Wu, Chao-Yuan and Girshick, Ross and Dollar, Piotr and Feichtenhofer, Christoph},
 booktitle = {International Conference on Learning Representations},
 editor = {Y. Yue and A. Garg and N. Peng and F. Sha and R. Yu},
 pages = {28085--28128},
 title = {SAM 2: Segment Anything in Images and Videos},
 volume = {2025},
 year = {2025}
}

@InProceedings{cotracker,
author="Karaev, Nikita
and Rocco, Ignacio
and Graham, Benjamin
and Neverova, Natalia
and Vedaldi, Andrea
and Rupprecht, Christian",
editor="Leonardis, Ale{\v{s}}
and Ricci, Elisa
and Roth, Stefan
and Russakovsky, Olga
and Sattler, Torsten
and Varol, G{\"u}l",
title="CoTracker: It Is Better to Track Together",
booktitle="Computer Vision -- ECCV 2024",
year="2025",
publisher="Springer Nature Switzerland",
address="Cham",
pages="18--35",
isbn="978-3-031-73033-7"
}

@misc{siglip2,
      title={SigLIP 2: Multilingual Vision-Language Encoders with Improved Semantic Understanding, Localization, and Dense Features}, 
      author={Michael Tschannen and Alexey Gritsenko and Xiao Wang and Muhammad Ferjad Naeem and Ibrahim Alabdulmohsin and Nikhil Parthasarathy and Talfan Evans and Lucas Beyer and Ye Xia and Basil Mustafa and Olivier Hénaff and Jeremiah Harmsen and Andreas Steiner and Xiaohua Zhai},
      year={2025},
      eprint={2502.14786},
      archivePrefix={arXiv},
      primaryClass={cs.CV},
}

@misc{openai2026gpt6astra,
  author={{OpenAI}},
  title={{GPT-6 Astra}: A New Generation of Intelligence},
  year={2026},
  month=sep,
  howpublished={OpenAI},
}

@article{moge2,
  title={Moge-2: Accurate monocular geometry with metric scale and sharp details},
  author={Wang, Ruicheng and Xu, Sicheng and Dong, Yue and Deng, Yu and Xiang, Jianfeng and Lv, Zelong and Sun, Guangzhong and Tong, Xin and Yang, Jiaolong},
  journal={Advances in Neural Information Processing Systems},
  volume={38},
  pages={35928--35959},
  year={2026}
}

@misc{anthropic2026claudeopus55,
  author = {{\noopsort{Claude}}{Anthropic}},
  title  = {{Claude Opus 5.5} System Card},
  year   = {2026},
  month  = sep
}

@inproceedings{walke2023bridgedata,
    title={BridgeData V2: A Dataset for Robot Learning at Scale},
    author={Walke, Homer and Black, Kevin and Lee, Abraham and Kim, Moo Jin and Du, Max and Zheng, Chongyi and Zhao, Tony and Hansen-Estruch, Philippe and Vuong, Quan and He, Andre and Myers, Vivek and Fang, Kuan and Finn, Chelsea and Levine, Sergey},
    booktitle={Conference on Robot Learning (CoRL)},
    year={2023}
}
}

\clearpage
\appendix
\section*{Appendix}
\noindent\textbf{Overview.} Section~\ref{sec:ur5} presents real-world UR5 experiments and robot executions. Section~\ref{sec:additional} analyzes how action drafts guide flow refinement and reports additional ablations and limitations. Section~\ref{sec:cross_source} evaluates real-world transfer across demonstration sources. Section~\ref{sec:simulation} presents simulation experiments. Section~\ref{sec:impl} describes the demonstration-to-action implementation. Section~\ref{sec:llm} reports the LLM-assisted baselines and their reasoning costs.

\raggedbottom
\graphicspath{{supp/figures/}}

\setcounter{figure}{0}\setcounter{table}{0}
\renewcommand{\thefigure}{S\arabic{figure}}
\renewcommand{\thetable}{S\arabic{table}}
\renewcommand{\theHfigure}{S\arabic{figure}}
\renewcommand{\theHtable}{S\arabic{table}}

\renewcommand{\mypara}[1]{\vspace{0.15em}\noindent\textbf{#1.}~}
\providecommand{\method}{\textsc{DemoPrior}}
\providecommand{\centercell}[1]{\multicolumn{1}{c}{#1}}

\setlength{\textfloatsep}{8pt plus 2pt minus 2pt}
\setlength{\dbltextfloatsep}{8pt plus 2pt minus 2pt}
\renewcommand{\topfraction}{0.95}
\renewcommand{\dbltopfraction}{0.95}
\renewcommand{\textfraction}{0.05}
\renewcommand{\floatpagefraction}{0.80}
\renewcommand{\dblfloatpagefraction}{0.80}
\setlength{\floatsep}{9pt plus 2pt minus 3pt}
\setlength{\intextsep}{8pt plus 2pt minus 3pt}

\section{Real-World UR5 Experiments}
\label{sec:ur5}

\subsection{Robot Platform and Training Data}
\label{sec:robotsetup}
\begin{figure}[H]
\centering
\includegraphics[width=\columnwidth]{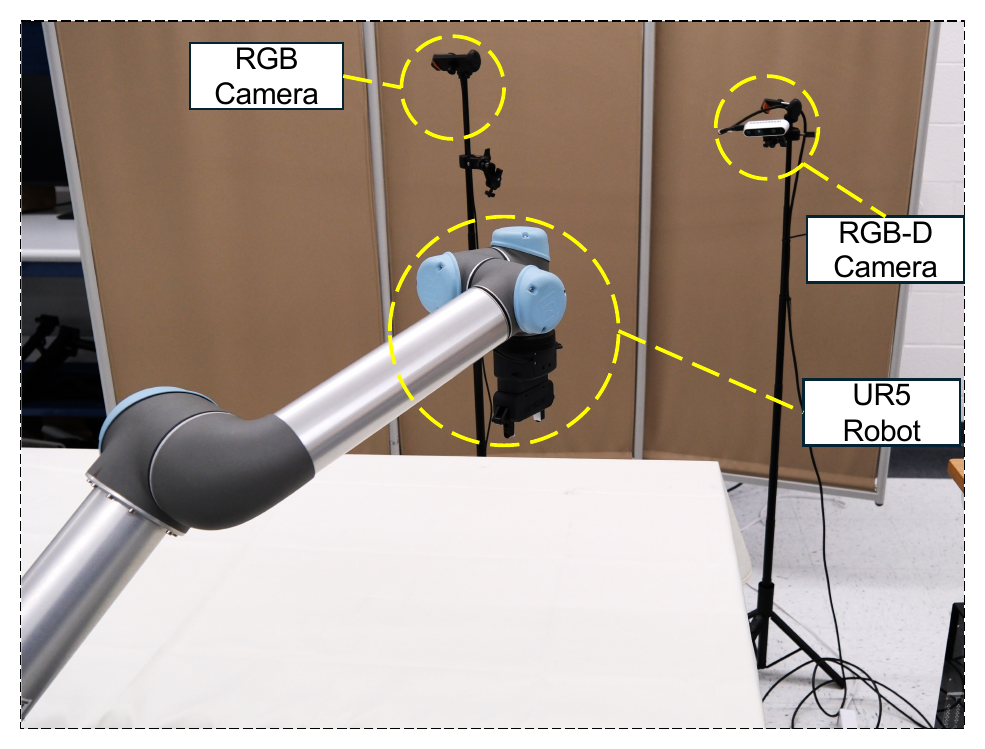}
\caption{\textbf{Real-world experiment setup.} The D435i provides RGB-D measurements for geometric transfer.}
\label{fig:hardware}
\end{figure}

The platform is a UR5 robot with a Gimatic KIT-UR-J two-finger gripper. The robot receives joint-position commands at $30\,$Hz. An Intel RealSense D435i RGB-D camera and an RGB camera record third-person views at $640\times480$, $30\,$fps. The policy uses two $224\times224$ RGB views and a seven-dimensional proprioceptive state. The RGB-D geometry is used in action-draft construction (Fig.~\ref{fig:hardware}).

\label{sec:realdata}
An SO-101 leader arm records the demonstrations, which are retargeted to the UR5. The dataset spans eight tasks with the training and evaluation split shown in Table~\ref{tab:realtraindata}. %
The $\pi_0$-initialized policy is fine-tuned for $15\mathrm{K}$ steps, batch size $32$, on four A100 $80\,$GB GPUs. All real-world experiments use this checkpoint.

\begin{table*}[!t]
\centering
\caption{\textbf{UR5 training demonstrations and evaluation split.} Training and seen-task evaluation share the policy training data.}
\label{tab:realtraindata}
\small
\setlength{\tabcolsep}{5pt}
\begin{tabular*}{\textwidth}{@{\extracolsep{\fill}}lp{.60\textwidth}rrl@{}}
\toprule
\# & Training instruction & Demos & Frames & Role \\
\midrule
0 & Pick up the black cube and place it in the bowl & 41 & 56,773 & Seen \\
1 & Pick up the banana and place it on the top of the drawer & 40 & 51,108 & Seen \\
2 & Pick up the banana and place it in the top drawer & 40 & 17,303 & Seen \\
3 & Pick up the tape and place it on top of the box & 40 & 25,188 & Train \\
4 & Pick up the marker pen from the cup and place it in the plate & 44 & 26,034 & Seen \\
5 & Pick up the cylinder and place it in the cup & 46 & 30,968 & Train \\
6 & Pick up the black cube into the box and close the box & 40 & 28,630 & Train \\
7 & Close the box, then place the banana on the box & 42 & 27,601 & Train \\
\midrule
 & \textbf{Total} & \textbf{333} & \textbf{263,605} & \\
\bottomrule
\end{tabular*}
\end{table*}

\subsection{Evaluation and Control}
\label{sec:ur5_protocol}
Each task is tested in ten episodes with rearranged objects and distractors. Success is defined by placing the object at its specified destination. The initial pose follows the demonstration, and unseen tasks use the start pose of a corresponding seen task. Each episode lasts up to 60 seconds. The policy predicts 50-step joint-action chunks, executes eight steps, and replans from new RGB observations. Flow refinement uses ten Euler steps: the first three joints and the gripper stop at $\tau^*=0.70$, and the remaining joints integrate to $\tau=0$. The controller uses asynchronous inference and blends successive chunks over eight control steps.

Language-only $\pi_0$, UniVLA, and DemoDiffusion are evaluated under the same task protocol (Table~\ref{tab:ur5_baselines}).

\begin{table*}[!t]
\centering
\caption{\textbf{Success rate on real-world UR5 tasks (\%).} Four training-distribution tasks and three held-out tasks are evaluated with ten trials each. DemoPrior uses one real-robot demonstration per task and achieves the highest average success on both seen and unseen tasks.}
\label{tab:ur5_baselines}
\small
\setlength{\tabcolsep}{3pt}
\begin{tabular*}{\textwidth}{@{\extracolsep{\fill}}lrrrr|r rrrr@{}}
\toprule
 & \multicolumn{5}{c}{Seen tasks} & \multicolumn{4}{c}{Unseen tasks} \\
\cmidrule(lr){2-6}\cmidrule(l){7-10}
Method & Cube--bowl & Banana--top & Banana--drawer & Marker--plate & Avg. & Cube--drawer & Banana--plate & Cube--plate & Avg. \\
\midrule
$\pi_0$ & 40.0 & \textbf{30.0} & 20.0 & 20.0 & 27.5 & 0.0 & 0.0 & 0.0 & 0.0 \\
UniVLA & 0.0 & 0.0 & 10.0 & 10.0 & 5.0 & 10.0 & 10.0 & 0.0 & 6.7 \\
DemoDiffusion & 30.0 & 20.0 & \textbf{60.0} & 30.0 & 35.0 & 0.0 & 0.0 & 0.0 & 0.0 \\
\textbf{DemoPrior} & \textbf{60.0} & \textbf{30.0} & 40.0 & \textbf{60.0} & \textbf{47.5} & \textbf{40.0} & \textbf{60.0} & \textbf{40.0} & \textbf{46.7} \\
\bottomrule
\end{tabular*}
\end{table*}

\subsection{Qualitative Robot Executions}
\label{sec:ur5_qual}
\begin{figure*}[!t]
\centering
\includegraphics[width=.98\textwidth]{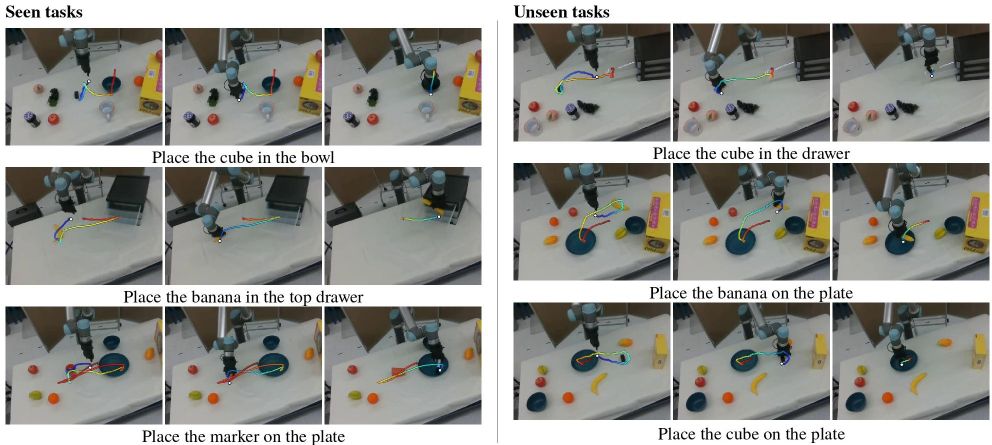}
\caption{\textbf{Real-world UR5 executions.} Three seen tasks (left) and three unseen tasks (right). Colored curves show end-effector trajectories. DemoPrior executes both seen and unseen tasks based on the demonstrations.}
\label{fig:ur5_rollouts}
\end{figure*}

Figure~\ref{fig:ur5_rollouts} presents six representative UR5 executions, grouped by seen and unseen task splits.

\section{Additional Analyses and Ablations}
\label{sec:additional}

\subsection{Action-Draft Integration}
\label{sec:integration_ablation}
Six variants of draft integration are compared: language-only $\pi_0$, Task Prior (Open-loop), draft conditioning, residual prediction, and draft-initialized flow with full or partial integration. The comparison isolates how the action draft enters policy execution (Table~\ref{tab:integration}).

\begin{table*}[!t]
\centering
\caption{\textbf{Uses of the demonstration-derived action draft.} Success rate (\%) averaged over five demonstrations per task. Using the action draft as the flow source with partial integration performs best across all settings.}
\label{tab:integration}
\small
\setlength{\tabcolsep}{5pt}
\begin{tabular*}{\textwidth}{@{\extracolsep{\fill}}lrrrr@{}}
\toprule
Method & LIBERO-90 unseen & LIBERO-40 & SimplerEnv official & SimplerEnv additional \\
\midrule
No draft ($\pi_0$) & 26.7 & 2.8 & 32.3 & 36.7 \\
Task Prior (Open-loop) & 57.7 & 36.5 & 31.9 & 45.2 \\
Conditioning & 19.4 & 3.3 & 23.1 & 22.3 \\
Residual prediction & 27.8 & 1.8 & 19.4 & 23.0 \\
Flow source + full integration & 46.1 & 27.9 & 21.9 & 13.3 \\
\textbf{Flow source + partial integration (DemoPrior)} & \textbf{76.1} & \textbf{59.2} & \textbf{51.2} & \textbf{65.8} \\
\bottomrule
\end{tabular*}
\end{table*}

\subsection{Flow Refinement}
\label{sec:flow_landscape}
\begin{figure*}[!t]
\centering
\includegraphics[width=.96\textwidth]{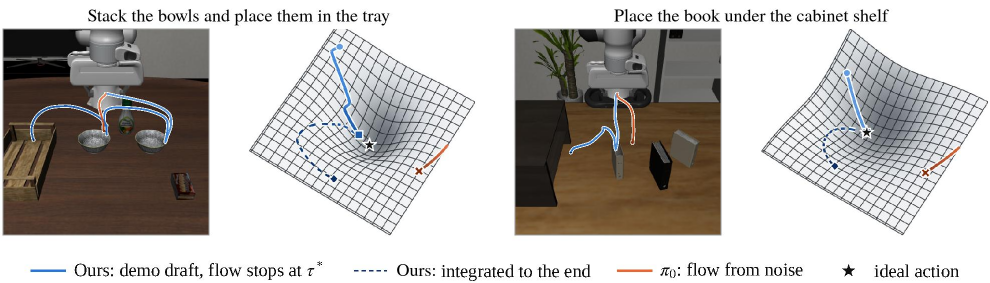}
\caption{\textbf{Flow refinement on two unseen LIBERO-90 tasks.} Each statistical landscape corresponds to one flow trajectory and is constructed from empirical failure rates, with lower regions indicating better execution. DemoPrior transforms the video-derived draft toward the desired low-failure region, while $\tau^*$ stops the flow near its best-performing point before further integration moves it away.}
\label{fig:flow_landscape}
\end{figure*}

Figure~\ref{fig:flow_landscape} visualizes how the action evolves during flow integration on unseen LIBERO-90 tasks. The landscape is constructed from empirical failure rates, with lower regions corresponding to better execution. DemoPrior moves progressively from a high-failure region toward the desired low-failure basin, while the original $\pi_0$ flow remains in a nearby region. The stopping point $\tau^*$ preserves the semantic and spatial structure carried by the draft near its best-performing region. Continuing integration can move the trajectory beyond that region and away from the desired action. Together, the trajectory and stopping behavior show how the flow refines demonstration-derived task information into executable actions.

\subsection{Action-Draft Perturbations}
\label{sec:draft_robustness}
Independent Gaussian noise is added to the test-time action draft at six standard deviations on held-out LIBERO-90 tasks (Table~\ref{tab:noise}).

\begin{table}[!htbp]
\centering
\caption{\textbf{Draft perturbations on held-out LIBERO-90 tasks.} Success rate (\%) under test-time Gaussian noise with standard deviation $\sigma$. DemoPrior retains at least 60\% success for draft noise up to $\sigma=0.3$.}
\label{tab:noise}
\small
\setlength{\tabcolsep}{3.4pt}
\begin{tabular}{@{}lrrrrrr@{}}
\toprule
$\sigma$ & $0$ & $0.1$ & $0.2$ & $0.3$ & $0.4$ & $0.5$ \\
\midrule
Success (\%) & 76.1 & 72.2 & 67.2 & 60.0 & 52.2 & 39.4 \\
\bottomrule
\end{tabular}
\end{table}

\noindent\textbf{Limitations.}
Our current evaluation focuses on single-arm manipulation, and extending
DemoPrior to dual-arm or more complex multi-effector systems remains an
interesting direction for future work.
In addition, we currently assume that each demonstration video contains
a single task, rather than multiple temporally composed tasks.
The flow-matching refinement also introduces additional inference steps,
and improving its runtime efficiency would make the method more practical
for higher-frequency control.

\section{Cross-Source Real-World Experiments}
\label{sec:cross_source}

\subsection{Evaluation Protocol}
\label{sec:cross_protocol}
Four demonstration sources are evaluated on the same three unseen UR5 tasks: cube-to-drawer, banana-to-plate, and cube-to-plate. Each source supplies one demonstration per task for ten trials with rearranged objects. The robot platform, policy weights, and control settings are shared across sources (Tables~\ref{tab:crossresults} and~\ref{tab:crosslatency}).

\begin{table}[H]
\centering
\caption{\textbf{Unseen-task success from different test-time demonstration sources.} Successful UR5 episodes out of ten per task. DemoPrior achieves at least 40\% average success with every demonstration source.}
\label{tab:crossresults}
\small
\setlength{\tabcolsep}{2.8pt}
\begin{tabular}{@{}lrrrr@{}}
\toprule
Source & Cube--drawer & Banana--plate & Cube--plate & Avg. \\
\midrule
Real robot & $4/10$ & $6/10$ & $4/10$ & $46.7\%$ \\
Human video & $6/10$ & $6/10$ & $7/10$ & $63.3\%$ \\
AI-generated & $3/10$ & $5/10$ & $4/10$ & $40.0\%$ \\
Simulation & $3/10$ & $5/10$ & $6/10$ & $46.7\%$ \\
\bottomrule
\end{tabular}
\end{table}
\begin{table}[H]
\centering
\caption{\textbf{Real-world inference and draft-construction latency across demonstration sources.} Inference values report the median with the p95 in parentheses, and control periods report the median with the p99. Inference latency and control period remain consistent across demonstration sources.}
\label{tab:crosslatency}
\small
\setlength{\tabcolsep}{3.0pt}
\begin{tabular}{@{}lrrr@{}}
\toprule
Source & Inference (ms) & Draft (s) & Servo (ms) \\
\midrule
Real robot & $100\,(105)$ & $13.0$ & $33.3\,(35.6)$ \\
Simulation & $121\,(133)$ & $3.0$ & $33.3\,(35.6)$ \\
AI-generated & $123\,(137)$ & $3.0$ & $33.3\,(35.6)$ \\
Human video & $122\,(134)$ & $2.9$ & $33.3\,(35.6)$ \\
\bottomrule
\end{tabular}
\end{table}

\subsection{Real-Robot Demonstrations}
\label{sec:robot_source}
Teleoperated UR5 executions are recorded as demonstration videos. Object- and destination-relative alignment transfers the motion extracted from the video to the current scene, followed by UR5 inverse kinematics.

\subsection{Human Demonstrations}
\label{sec:human_source}
\begin{figure*}[!t]
\centering
\includegraphics[width=.97\textwidth]{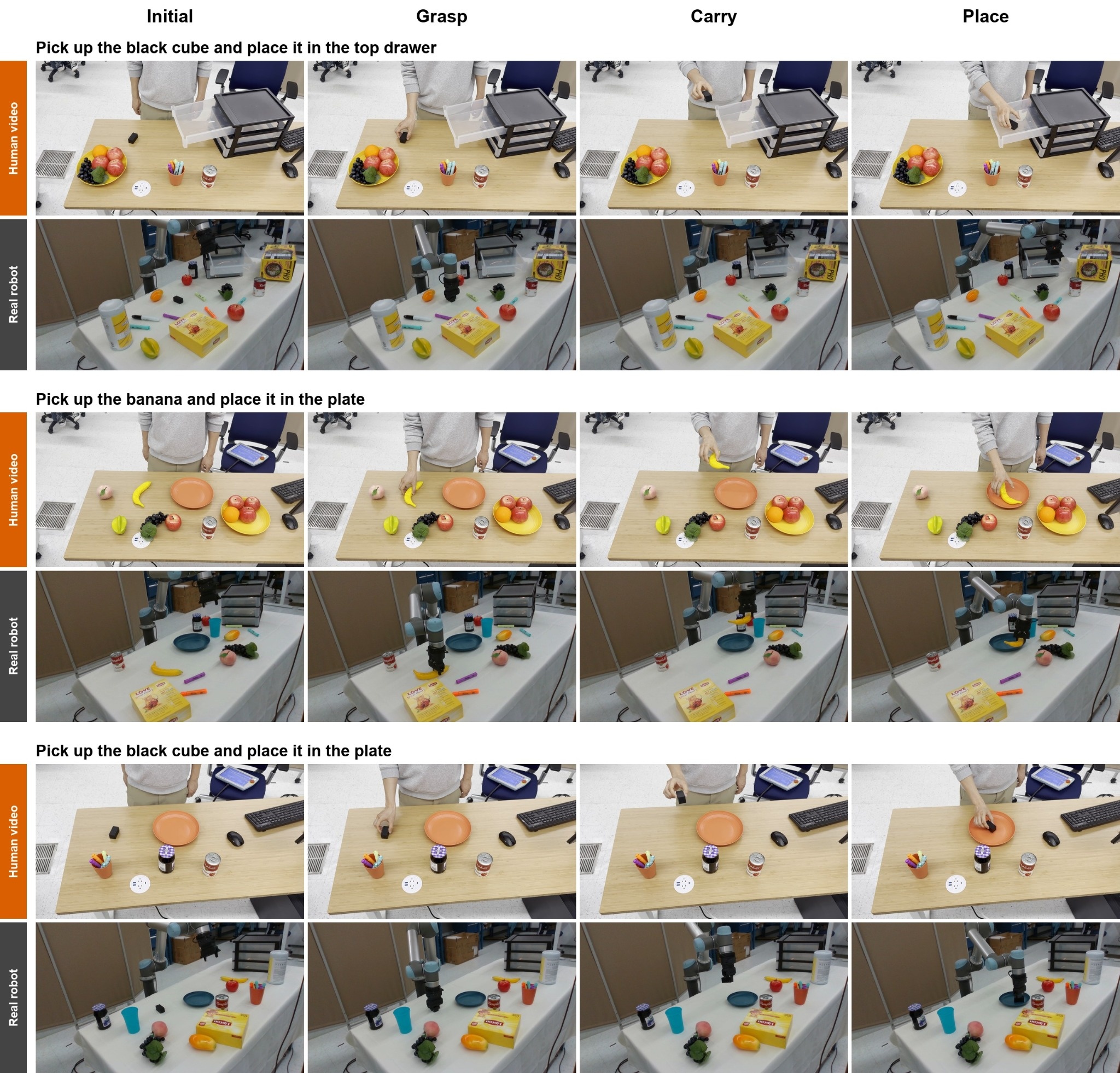}
\caption{\textbf{Human-video transfer.} Demonstration and UR5 execution frames for three unseen tasks. DemoPrior learns unseen tasks from human demonstrations across embodiments and scenes.}
\label{fig:human}
\end{figure*}

iPhone videos record humans performing each unseen task. Object tracking and monocular geometry recover the 3D transfer path, which is aligned with the execution-scene geometry before conversion to UR5 actions. Figure~\ref{fig:human} pairs the video and execution frames. Human demonstrations were performed by consenting members of the research team. The videos capture only hands and torsos and contain no faces or other personally identifiable information.

\begin{figure*}[!t]
\centering
\includegraphics[width=.97\textwidth]{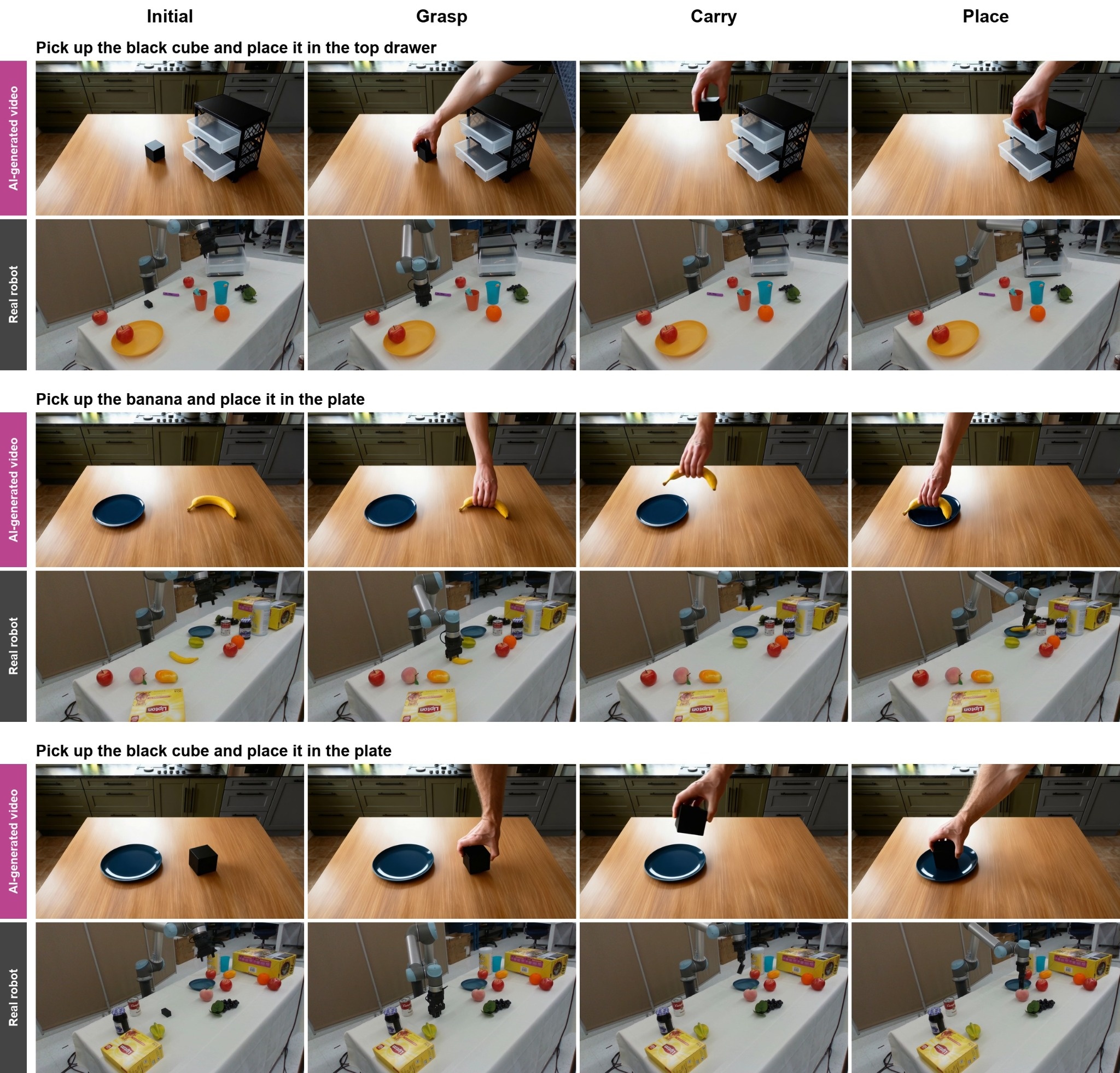}
\caption{\textbf{AI-generated-video transfer.} Generated demonstrations and UR5 executions on three unseen tasks. DemoPrior executes the generated demonstrations on the UR5 despite differences in scene and embodiment.}
\label{fig:generated}
\end{figure*}

\subsection{AI-Generated Demonstrations}
\label{sec:ai_source}
Qwen-Image-Edit-2511 creates realistic, task-specific initial frames from a rendered LIBERO scene and reference images of the real objects. Wan2.2-I2V-A14B generates single-hand manipulation videos using the LightX2V four-step model. Four seeds are sampled per task, and one video is selected as the demonstration. The generator prompts specify a fixed camera and the manipulation described by the task instruction. Table~\ref{tab:genvideo} records the generation settings, and Fig.~\ref{fig:generated} shows the paired executions.

\begin{table}[H]
\centering
\caption{\textbf{AI-generated video settings.} Times are per generated video.}
\label{tab:genvideo}
\small
\setlength{\tabcolsep}{3.5pt}
\begin{tabular}{@{}lcc@{}}
\toprule
Setting & Value & Detail \\
\midrule
Video model & Wan2.2-I2V-A14B & LightX2V \\
Video seeds & $0,1,2,3$ & per task \\
Video frames & $81$ & $16\,$fps \\
Resolution & \multicolumn{2}{c}{$832\!\times\!480$} \\
Video steps & $4$ & guidance $1.0$ \\
Image edit steps & $40$ & true CFG $4.0$ \\
Cube--drawer & $137$--$138\,$s & A40 \\
Banana--plate & $138\,$s & A40 \\
Cube--plate & $166$--$167\,$s & RTX 3090 \\
\bottomrule
\end{tabular}
\end{table}

\subsection{Simulation Demonstrations}
\label{sec:simulation_source}
\begin{figure*}[!t]
\centering
\includegraphics[width=.96\textwidth]{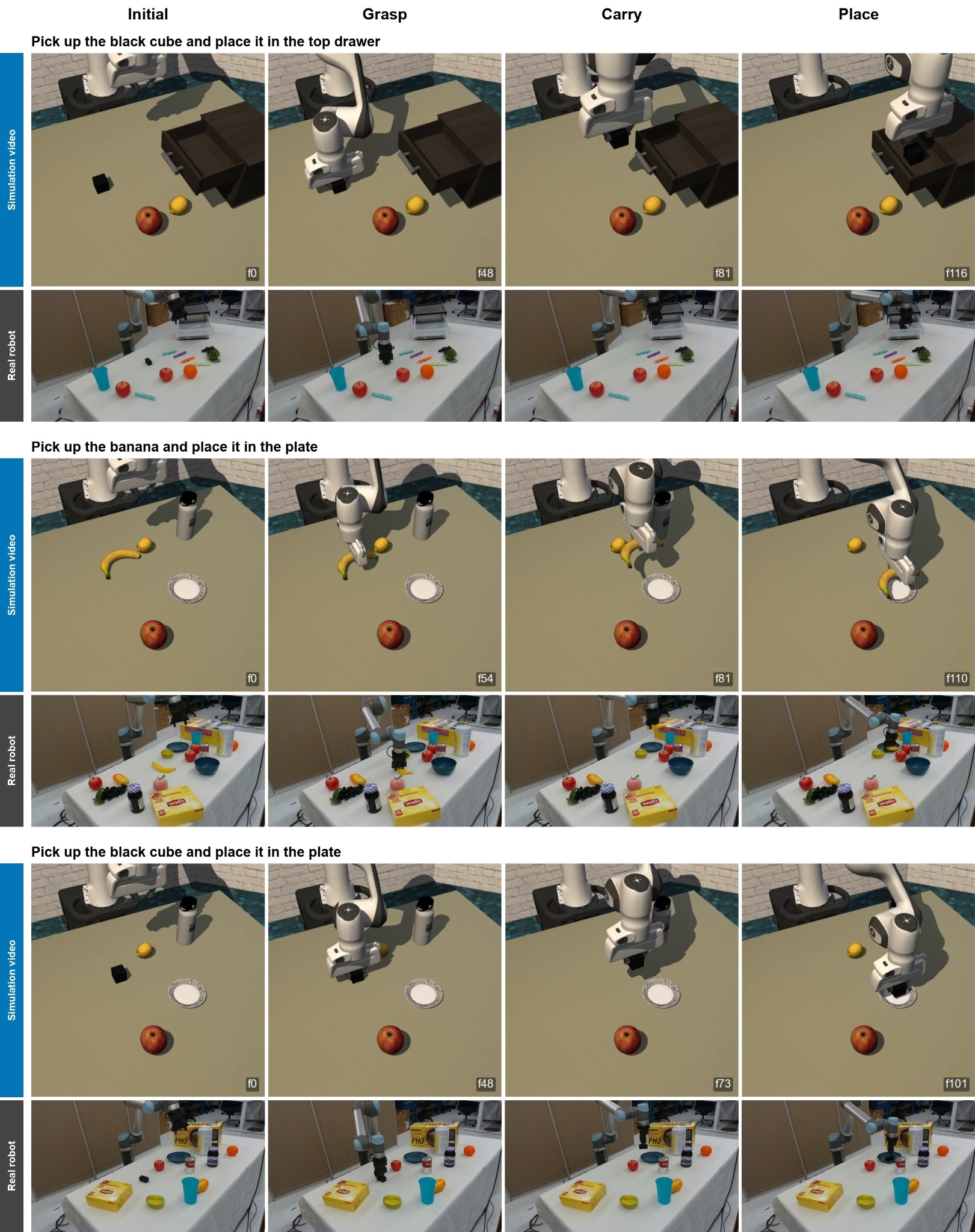}
\caption{\textbf{Simulation-to-real transfer.} Simulated demonstrations and UR5 executions on three unseen tasks. DemoPrior transfers simulated robot demonstrations to the physical UR5 across scene and embodiment gaps.}
\label{fig:sim2real}
\end{figure*}

Robot end-effector trajectories and gripper phases are extracted from the simulation video. The demonstrated motion is aligned with the observed physical objects, then converted to UR5 joint-space drafts through inverse kinematics. Figure~\ref{fig:sim2real} pairs each simulated demonstration with its physical execution.

\section{Simulation Experimental Details}
\label{sec:simulation}

\begin{figure*}[!t]
\centering
\includegraphics[width=.96\textwidth]{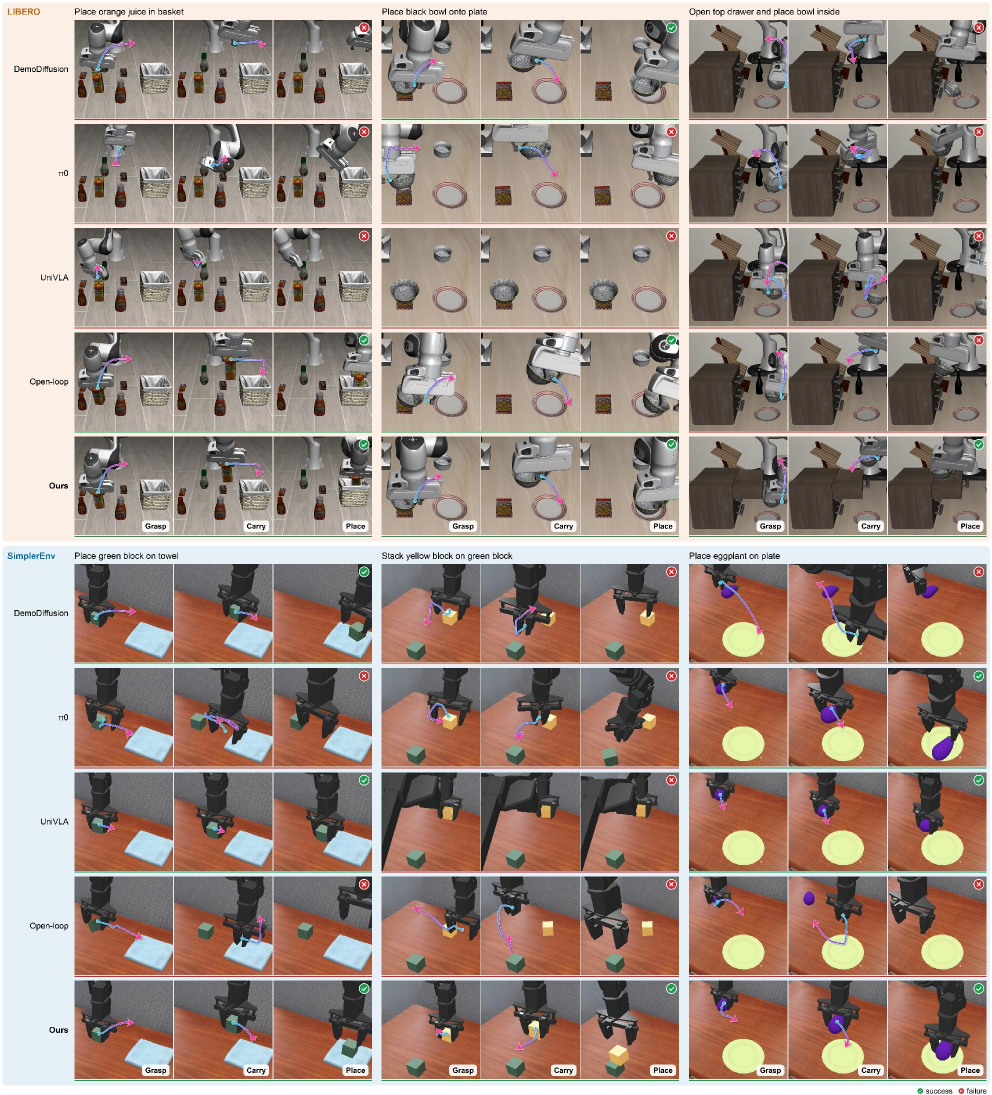}
\caption{\textbf{Qualitative results on LIBERO and SimplerEnv.} Executions of five methods on unseen tasks. Green checks indicate success and red crosses indicate failure. DemoPrior succeeds on the complex and multi-stage tasks that all baselines fail, because it learns to execute unseen tasks from the demonstration prior.}
\label{fig:simqual}
\end{figure*}

\subsection{LIBERO Settings}
\label{sec:benchmarks}
LIBERO-90 uses a Franka robot in robosuite at $20\,$Hz. Observations comprise third-person and wrist RGB views plus an eight-dimensional state. A task-level split (seed 0) assigns 72 tasks to training and 18 to unseen evaluation, and 18 of the training tasks are sampled for seen evaluation. LIBERO-40 uses the disjoint Spatial, Object, Goal, and Long suites (39 evaluated tasks). Each task uses five demonstrations selected from trajectories demo\_10--demo\_49: retain the modal gripper-transition count and select the five shortest trajectories. Each demonstration is run from ten official initial states. The horizons are 520 steps for LIBERO-90 and 220/280/300/520 steps for the four LIBERO-40 suites.

\subsection{SimplerEnv Settings}
The WidowX--BridgeData V2 setting runs at $5\,$Hz. Its four official tasks cover spoon-to-towel, carrot-to-plate, green-on-yellow stacking, and eggplant-to-basket. Five additional held-out tasks cover eggplant-to-plate, eggplant-to-towel, yellow-on-green stacking, green-to-plate, and green-to-towel. Each task is tested under 24 object arrangements, with a 60-step horizon (120 for eggplant-to-basket). Training and inference settings are listed in Table~\ref{tab:simconfig}.

\begin{table}[H]
\centering
\caption{\textbf{Simulation training and inference settings.}}
\label{tab:simconfig}
\small
\setlength{\tabcolsep}{3.7pt}
\begin{tabular}{@{}lcc@{}}
\toprule
Setting & LIBERO & SimplerEnv \\
\midrule
Backbone & $\pi_0$ base & $\pi_0$ base \\
Training steps & $30\mathrm{K}$ & $5\mathrm{K}$ \\
Effective batch size & $32$ & $32$ \\
Peak learning rate & $2.5\!\times\!10^{-5}$ & $2.5\!\times\!10^{-5}$ \\
AdamW weight decay & $10^{-10}$ & $10^{-10}$ \\
Gradient clip norm & $1.0$ & $1.0$ \\
Training source noise $\sigma$ & $0.1$ & $0.1$ \\
Pure-noise source fraction & $10\%$ & $10\%$ \\
Training GPUs & $2\!\times\!$A100 & $2\!\times\!$A100 \\
Training time & $12.6\,$h & $2.3\,$h \\
Action chunk $H$ & $50$ & $50$ \\
Executed steps / chunk & $8$ & $5$ \\
Flow steps & $10$ & $10$ \\
Translation/gripper stop $\tau^*$ & $0.75$ & $0.75$ \\
Orientation stop $\tau^*$ & $0$ & $0$ \\
Test source noise $\sigma$ & $0$ & $0$ \\
Per-chunk latency (A100) & $88\,$ms & $88\,$ms \\
\bottomrule
\end{tabular}
\end{table}

\subsection{Baseline Implementations}
\label{sec:sim_baselines}
\mypara{Language-only $\pi_0$}
The base policy is fine-tuned with language instructions using the same training split and budget as DemoPrior.

\mypara{UniVLA}
LIBERO uses the released univla-7b initialization with fine-tuning on the LIBERO-90 training split. SimplerEnv uses the released Bridge-fine-tuned model.

\mypara{DemoDiffusion}
DemoDiffusion shares the language-only $\pi_0$ weights and transferred action drafts. It initializes denoising from an interpolation of the draft and Gaussian noise, then integrates to zero.

\mypara{Task Prior (Open-loop)}
The transferred action draft is executed directly as an open-loop task prior.

\subsection{Qualitative Simulation Results}
\label{sec:simqual}
Figure~\ref{fig:simqual} compares the executions of five methods on unseen LIBERO and SimplerEnv tasks. DemoPrior executes these unseen tasks by following the demonstrated spatial motion while adapting actions to the evaluation scene.

\section{Demonstration-to-Action Implementation}
\label{sec:impl}

\subsection{Video Perception and 3D Geometry Recovery}
\label{sec:impl_perception}
The task instruction specifies the manipulated object and target. Because SAM2 is trained primarily on real images and is less reliable on rendered scenes, simulation uses ground-truth object masks. Real-world and cross-source evaluations use the full perception pipeline, with SAM2 for object segmentation and SigLIP2 for semantic matching between demonstration and execution objects.

Object positions are taken as the centroids of the segmented 3D point clouds. D435i depth is back-projected through camera intrinsics and transformed into robot coordinates to construct the action draft. For demonstration videos, CoTracker tracking, MoGe-2 monocular geometry, and the RANSAC-fitted support plane provide the 3D transport trajectory.

\subsection{Task-Relative Motion Transfer}
\label{sec:impl_transfer}
The manipulated object and placement target serve as scene anchors. Let $\mathbf{q}_{\mathrm{on}}$ and $\mathbf{d}$ denote the demonstration grasp point and target reference position, and $\mathbf{q}'_{\mathrm{on}}$ and $\mathbf{d}'$ the corresponding execution points. The transfer offsets are $\mathbf{q}'_{\mathrm{on}}-\mathbf{q}_{\mathrm{on}}$ and $\mathbf{d}'-\mathbf{d}$. These offsets align the grasp and placement portions of the demonstration trajectory, preserving its intermediate transport structure.

\subsection{Action Draft Construction}
\label{sec:impl_draft}
The transferred end-effector path is converted to the policy action space. For the UR5, inverse kinematics gives joint targets and the grasp/release phases set the binary gripper state. Human, generated, and simulated video demonstrations produce 600-step drafts. Each UR5 episode constructs its action draft from a new RGB-D observation. At replanning, the remaining draft is shifted to start from the current end-effector position, and the shift decays to zero before the next interaction point. Simulated benchmarks use time-aligned segments of the transferred draft.

\subsection{Policy Training and Inference}
\label{sec:impl_policy}
DemoPrior fine-tunes the $\pi_0$ flow-matching policy to refine task-prior drafts. Given a normalized expert action chunk $\bar{\mathbf{A}}$, normalized draft $\bar{\mathbf{p}}$, and Gaussian noise $\boldsymbol\epsilon$, the flow source is $\mathbf{S}=\bar{\mathbf{p}}+\sigma\boldsymbol\epsilon$ and the interpolation is $\mathbf{X}_\tau=\tau\mathbf{S}+(1-\tau)\bar{\mathbf{A}}$. Training drafts are constructed from ground-truth trajectories of different rollouts of the same training task.

The draft initializes inference at $\tau=1$. Partial integration stops the task-structured action dimensions at $\tau^*$, while the remaining dimensions are refined to $\tau=0$. Translation and gripper dimensions are partially refined in simulation, whereas the first three joint dimensions and the gripper are partially refined on the UR5. Tables~\ref{tab:simconfig} and~\ref{tab:crosslatency} provide benchmark and physical execution settings.

\begin{table*}[!t]
\centering
\caption{\textbf{Claude Opus 5.5 + $\pi_0$: success and test-time reasoning cost.} Decisions, interventions, and reasoning time are averages per episode (five episodes per task). Claude Opus 5.5 + $\pi_0$ succeeds in 38 of 50 episodes but intervenes 19.7 times per episode on average.}
\label{tab:claude}
\footnotesize
\renewcommand{\arraystretch}{1.03}
\setlength{\tabcolsep}{5pt}
\begin{tabular*}{\textwidth}{@{\extracolsep{\fill}}lrrrr@{}}
\toprule
Held-out task & Success & Decisions & Modify + takeover & LLM time (min) \\
\midrule
Put the butter in the tray & $5/5$ & 19.0 & 6.8 & 9.6 \\
Put the tomato sauce in the tray & $5/5$ & 36.4 & 19.6 & 21.3 \\
Put the ketchup in the basket & $2/5$ & 72.4 & 38.0 & 37.6 \\
Stack the bowls and place them in the tray & $0/5$ & 73.6 & 40.6 & 40.1 \\
Put the chocolate pudding to the left of the plate & $5/5$ & 34.8 & 19.8 & 15.8 \\
Place the book under the cabinet shelf & $1/5$ & 63.4 & 35.8 & 35.1 \\
Open the top drawer of the cabinet & $5/5$ & 6.6 & 0.6 & 3.1 \\
Place the book in the back compartment of the caddy & $5/5$ & 27.6 & 9.8 & 19.0 \\
Close the microwave & $5/5$ & 30.6 & 16.4 & 18.8 \\
Put the frying pan on top of the cabinet & $5/5$ & 24.6 & 10.0 & 10.1 \\
\midrule
\textbf{Average / total} & \textbf{$38/50$} & \textbf{38.9} & \textbf{19.7} & \textbf{21.1} \\
\bottomrule
\end{tabular*}
\end{table*}
\begin{table*}[!t]
\centering
\caption{\textbf{GPT-6 Astra + $\pi_0$: per-task success and reasoning cost.} Decisions, interventions, latency, and tokens are averaged over five episodes per task. Input tokens are in millions and output tokens are in thousands. GPT-6 Astra + $\pi_0$ succeeds in 29 of 50 episodes and intervenes 13.0 times per episode on average.}
\label{tab:astra}
\footnotesize
\renewcommand{\arraystretch}{1.03}
\setlength{\tabcolsep}{5pt}
\begin{tabular*}{\textwidth}{@{\extracolsep{\fill}}lrrrrrr@{}}
\toprule
Held-out task & Success & Decisions & Modify + takeover & Time (min) & Input (M) & Output (K) \\
\midrule
Put the butter in the tray & $5/5$ & 20.6 & 6.6 & 10.0 & 1.87 & 15.3 \\
Put the tomato sauce in the tray & $5/5$ & 21.6 & 9.8 & 10.7 & 2.04 & 16.5 \\
Put the ketchup in the basket & $4/5$ & 29.6 & 7.6 & 15.0 & 3.84 & 21.7 \\
Stack the bowls and place them in the tray & $0/5$ & 48.2 & 17.8 & 24.8 & 8.00 & 37.7 \\
Put the chocolate pudding to the left of the plate & $0/5$ & 50.8 & 19.2 & 25.7 & 8.38 & 37.6 \\
Place the book under the cabinet shelf & $0/5$ & 55.2 & 25.4 & 29.1 & 10.07 & 44.1 \\
Open the top drawer of the cabinet & $5/5$ & 6.2 & 0.0 & 2.8 & 0.29 & 4.3 \\
Place the book in the back compartment of the caddy & $4/5$ & 20.6 & 5.4 & 10.4 & 2.54 & 15.9 \\
Close the microwave & $1/5$ & 58.8 & 32.0 & 30.7 & 11.04 & 45.0 \\
Put the frying pan on top of the cabinet & $5/5$ & 26.2 & 6.6 & 11.6 & 2.74 & 18.1 \\
\midrule
\textbf{Average / total} & \textbf{$29/50$} & \textbf{33.8} & \textbf{13.0} & \textbf{17.1} & \textbf{5.08} & \textbf{25.6} \\
\bottomrule
\end{tabular*}
\end{table*}

\section{LLM-Assisted Baselines}
\label{sec:llm}
\subsection{Control and Interaction Protocol}
\label{sec:llm_protocol}
Claude Opus 5.5 and GPT-6 Astra control the same language-only $\pi_0$ policy, trained on the LIBERO-90 training split. At each query, the LLM receives the task instruction, third-person and wrist RGB views, robot state, and a proposed $15\times7$ action chunk. The episode interaction history is retained. The LLM can accept the proposal, modify a short action prefix, or take over temporarily with bounded end-effector commands. Accepting a new policy proposal returns control to $\pi_0$.

Ten held-out tasks are evaluated from five initial states each, at $20\,$Hz with a 520-step horizon. Both LLMs use their highest available reasoning setting. LLM time measures reasoning latency per episode.

\subsection{Controller Configurations}
\label{sec:llm_prompts}
Both controllers use the task, observations, robot state, and episode history to evaluate each proposed $\pi_0$ action.

\subsection{Detailed Results and Reasoning Cost}
\label{sec:llm_detail}
Tables~\ref{tab:claude} and~\ref{tab:astra} report per-task results. DemoPrior succeeds in $36/50$ episodes without LLM calls. Claude Opus 5.5 consumes $12.51\mathrm{M}$ input and $113.6\mathrm{K}$ output tokens per episode. Claude Opus 5.5 and GPT-6 Astra modify or take over $50.7\%$ and $38.6\%$ of decisions, which affects $33.2\%$ and $18.8\%$ of control steps, respectively.

\balance

\end{document}